\documentclass[10pt,twocolumn,letterpaper]{article}

\usepackage[pagenumbers]{cvpr}

\usepackage{multirow}
\usepackage{makecell}

\graphicspath{{figures/}}

\newcommand{\method}{MPGS-SLAM\xspace}

\newcommand{\SE}[1]{\mathrm{SE}(#1)}
\newcommand{\Sim}[1]{\mathrm{Sim}(#1)}
\newcommand{\T}{\mathbf{T}}

\newcommand{\X}{\mathbf{X}}
\newlength{\eqtextbaselineskip}
\newcommand{\eqsize}[1]{\setlength{\eqtextbaselineskip}{\baselineskip}#1\setlength{\baselineskip}{\eqtextbaselineskip}}

\AtBeginDocument{\crefname{appendix}{App.}{App.}\Crefname{appendix}{Appendix}{Appendices}}

\definecolor{cvprblue}{rgb}{0.21,0.49,0.74}

\def\confName{CVPR}
\def\confYear{2027}

\title{MPGS-SLAM: Robust Metric Gaussian Splatting SLAM from a Single Plenoptic Camera}

\usepackage{xcolor}
\usepackage{colortbl}

\definecolor{rankfirst}{HTML}{FCD1D1}
\definecolor{ranksecond}{HTML}{FCE5C5}
\definecolor{rankthird}{HTML}{FFF2C2}
\newcommand{\rankbox}[2]{{\setlength{\fboxsep}{0pt}\colorbox{#1}{\hspace{1.5pt}\strut #2\hspace{1.5pt}}}}
\newcommand{\first}[1]{\rankbox{rankfirst}{#1}}
\newcommand{\second}[1]{\rankbox{ranksecond}{#1}}

\newcommand{\rankchip}[2]{%
  {\setlength{\fboxsep}{0pt}%
   \colorbox{#1}{\hspace{3pt}\strut #2\hspace{3pt}}}}

\usepackage[pagebackref,breaklinks,colorlinks,allcolors=cvprblue]{hyperref}

\author{Qing Cheng$^{1,2}$ \quad Binyu Fang$^{1}$ \quad Clemens Heckmann$^{1}$ \quad Julian J. Zirbel$^{1,3}$\\
Aymeric Fleith$^{1,3}$ \quad Daniel Cremers$^{1,2}$ \quad Niclas Zeller$^{3}$\\[4pt]
{\normalsize $^{1}$Technical University of Munich \quad $^{2}$MCML \quad $^{3}$Karlsruhe University of Applied Sciences}
}

\begin{document}
\twocolumn[{%
  \renewcommand\twocolumn[1][]{#1}%
  \maketitle
  \begin{center}
  \captionsetup{type=figure}
  \begin{minipage}[b]{0.3\linewidth}
    \centering
    \includegraphics[height=4.5cm]{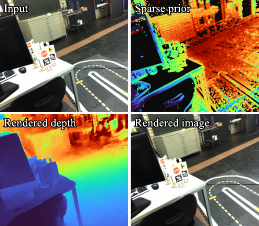}\\
    {\footnotesize (a) Depth pipeline \& rendering}
  \end{minipage}\hfill
  \begin{minipage}[b]{0.3\linewidth}
    \centering
    \includegraphics[height=4.5cm]{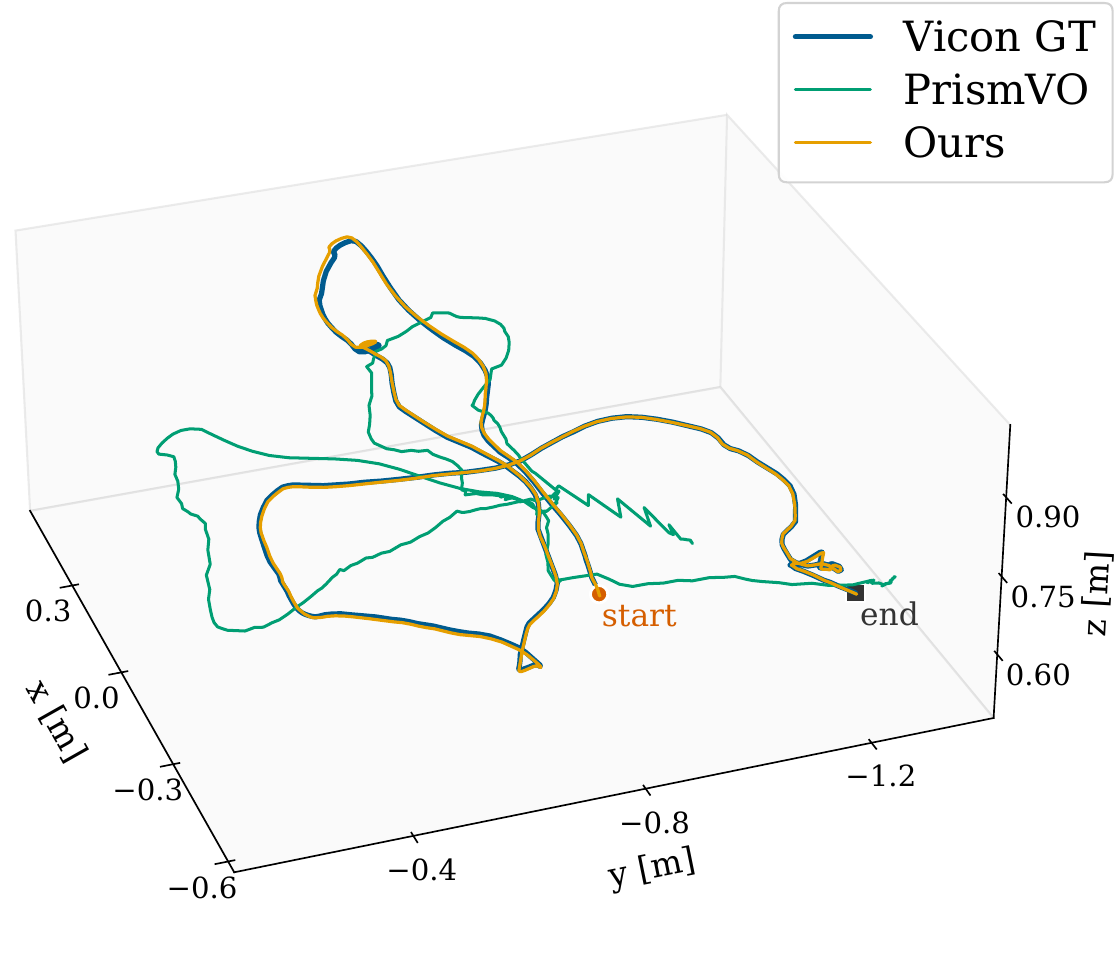}\\
    {\footnotesize (b) 3D trajectory vs.\ baseline}
  \end{minipage}\hfill
  \begin{minipage}[b]{0.3\linewidth}
    \centering
    \includegraphics[height=4.5cm]{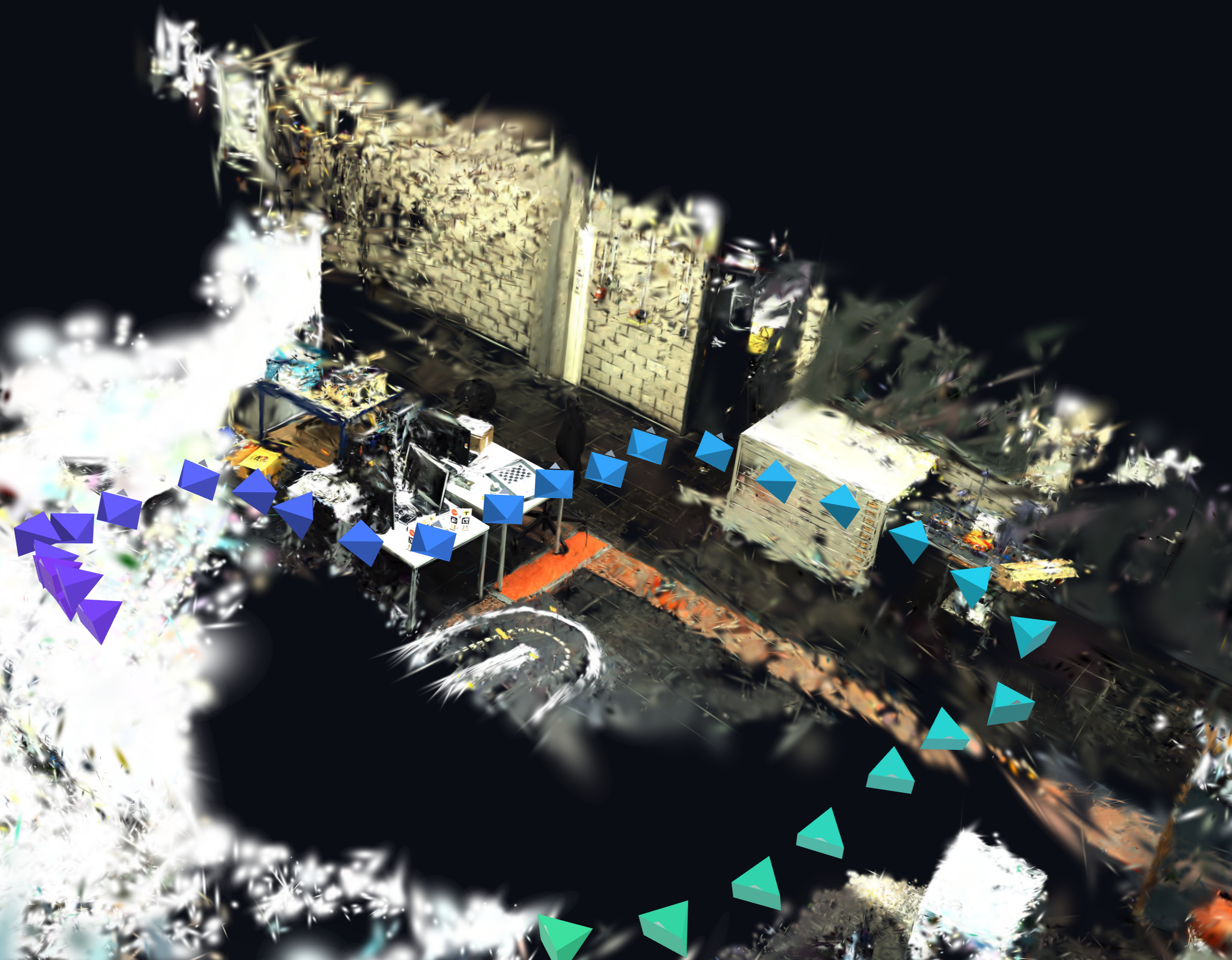}\\
    {\footnotesize (c) Gaussian map + keyframe poses}
  \end{minipage}
  \captionof{figure}{
  (a) RGB image and sparse depth prior inputs and rendered image and depth.
  (b) SE(3)-aligned trajectory against PRISM-VO~\cite{fleith2026prismvo} and Vicon GT of one scene.
  (c) Reconstructed 3D Gaussian map with keyframe poses.}
  \label{fig:teaser}
  \vspace{-6pt}
\end{center}

}]

\begin{abstract}
Metric scale is what monocular SLAM lacks, and the usual remedy requires a second device.
A focused plenoptic camera delivers images and decoded metric depth maps, yet the systems built on it stop at sparse odometry, and Gaussian splatting SLAM, which delivers dense and renderable maps, has no metric scale from a single camera.
We present MPGS-SLAM, the first online metric Gaussian splatting SLAM for a single focused plenoptic camera.
The plenoptic depth enters a metric bundle adjustment, a learned dense bundle adjustment with the depth as metric anchors, so poses and map are metric in every stage, and one scale per keyframe stops the depth's errors from bending the trajectory.
This holds only if the depth's error is treated by its structure rather than as noise, so we model it hierarchically: a systematic bias calibrated once per camera, a per-frame scale error removed online by metric scale alignment while the prior's absolute scale is kept, and per-pixel noise entered as a weight.
Guarded bundle-adjustment steps keep tracking stable on fast and low-texture stretches, where the image offers little to match and the depth few anchors.
On LiFMCR, MPGS-SLAM lowers the metric trajectory error against the plenoptic odometry PRISM-VO from 84.86 to 7.06\,mm, and from 413.97 to 11.55\,mm on hard sequences, and it carries over to the SSPVO dataset.
We also introduce LiFLab, to our knowledge the first dataset on which the depth of a plenoptic SLAM map can be evaluated against a reference depth sensor. On its four recordings MPGS-SLAM has the lowest trajectory error and the lowest depth error without scaling.
\end{abstract}

\section{Introduction}
\label{sec:intro}

Monocular SLAM recovers the camera trajectory and the map only up to scale~\cite{davison2007monoslam,murartal2015orbslam,engel2014lsdslam,engel2018dso,teed2021droid,teed2023dpvo}.
Metric scale comes from additional sensors: a stereo pair~\cite{murartal2017orbslam2,wang2017stereodso}, an RGB-D or time-of-flight sensor~\cite{newcombe2011kinectfusion,murartal2017orbslam2}, or an inertial measurement unit (IMU)~\cite{qin2018vinsmono,campos2021orbslam3}.
Each additional sensor requires an additional calibration.
A focused plenoptic camera records, through one lens in one exposure, a light field of overlapping micro-images. From it a total-focus image and a depth map are computed~\cite{perwass2012single,zeller2015probabilistic}, and calibration makes the depth metric~\cite{zeller2016metric,fleith2024lifcal}.
Thus, one passive sensor delivers both an intensity image and a metric depth.

The SLAM systems built for plenoptic cameras so far focus only on odometry~\cite{zeller2018scale,fleith2026prismvo}.
They track sparse points in a sliding window, so they return neither dense geometry nor appearance and do not optimise the trajectory globally.
Dense SLAM with a 3D Gaussian map~\cite{kerbl2023gaussians} delivers dense geometry and renderable appearance.
From one camera, however, it does not provide metric scale: the reconstruction is up to scale or leans on a learned depth prior that has no scale of its own~\cite{zhang2025hislam2,sandstrom2025splatslam,zhang2024glorie}.
We therefore propose a metric Gaussian splatting SLAM for a single focused plenoptic camera.

Existing systems enter a metric depth as a measurement in a metric bundle adjustment, which minimises a reprojection or photometric error and a depth residual balanced by one weight~\cite{teed2021droid,fleith2026prismvo}.
This weight only trades the two terms against each other. A high weight passes the depth errors into the poses, and a low weight lets the scale drift.
PRISM-VO weights each depth residual by the inverse variance of the depth estimator and balances it adaptively against its photometric error~\cite{fleith2026prismvo,zeller2015probabilistic}.
We find, however, that the decoded depth~\cite{zeller2015probabilistic} of the LiFMCR cameras~\cite{fleith2026lifmcr} carries three kinds of error: a systematic bias, a per-frame scale error and per-pixel noise.
A per-pixel variance models only the last, so the first two pass through the depth residual into the metric scale.
We therefore model the error hierarchically:
we propose a radial correction to calibrate the systematic bias once per camera,
metric scale alignment (MSA) to remove the per-frame scale error from the multi-view consistency of the correspondences,
and a noise model that weights each depth by its expected per-pixel noise in the bundle adjustment.
Treated this way, the depth supplies the metric scale and its errors stay out of the shape of the reconstruction.

The depth sets the scale only while the tracker keeps the pose.
On fast and low-texture stretches both signals weaken at once: the correspondences turn unreliable and few pixels keep a depth.
A learned dense bundle adjustment then accepts every step and keeps the correspondences of past keyframes at their last weight, so one bad step compounds~\cite{teed2021droid}.
We add three safeguards: motion extrapolation for the start pose of a new keyframe~\cite{engel2018dso}, step control that rejects a step that raises the reprojection residual~\cite{nocedal2006numerical}, and a robust kernel~\cite{huber1964robust} that bounds the pull of the stored correspondences.
The last two are guards that classical SLAM has long used and the learned dense pipelines dropped.

In sum, \method is a metric Gaussian splatting SLAM for a single focused plenoptic camera: the depth prior as metric anchors in a metric bundle adjustment at every stage under the hierarchical error model, and a tracker that keeps the pose on fast and low-texture stretches.
On LiFMCR~\cite{fleith2026lifmcr} the metric translation error after $\SE{3}$ alignment is 7.06\,mm against 84.86\,mm for PRISM-VO.
We also introduce LiFLab, a dataset with pose and depth ground truth recorded by a plenoptic camera, a stereo pair and a time-of-flight camera (\cref{sec:liflab}).
On it \method has the lowest trajectory error on every recording and the lowest depth error without scaling.
On the SSPVO dataset~\cite{zeller2018sspvo} \method matches or exceeds PRISM-VO in every precision class of all four metrics.

In summary, our contributions are:
\begin{itemize}
    \item \textbf{System.} \method is the first online Gaussian splatting SLAM for a single focused plenoptic camera. It reconstructs the camera trajectory and a 3D Gaussian map in metric scale from one passive sensor.
    \item \textbf{Metric scale alignment.} We propose metric scale alignment, which estimates per-keyframe scale error from the multi-view consistency of the correspondences and removes it from the depth prior while keeping the prior's absolute scale, reducing the conflict between the metric scale of the prior and the shape of the reconstruction.
    \item \textbf{Hierarchical error model of the plenoptic depth.} We find that the decoded depth carries a systematic bias, a per-frame scale error and per-pixel noise, and we treat each at its own extent: a radial correction calibrated once per camera, MSA online, and a noise model as the weight of each depth in the bundle adjustment.
    \item \textbf{Robust tracking.} We add three safeguards so that the tracker keeps the pose on fast and low-texture stretches: motion extrapolation, a robust kernel on stored correspondences, and step control.
    \item \textbf{LiFLab dataset.} We record a dataset of four indoor sequences with a plenoptic camera, a stereo pair and a time-of-flight camera, with pose and depth ground truth. To our knowledge it is the first dataset on which the depth of a plenoptic SLAM map can be evaluated.
\end{itemize}

\begin{figure*}[t]
  \centering
  \includegraphics[width=\linewidth]{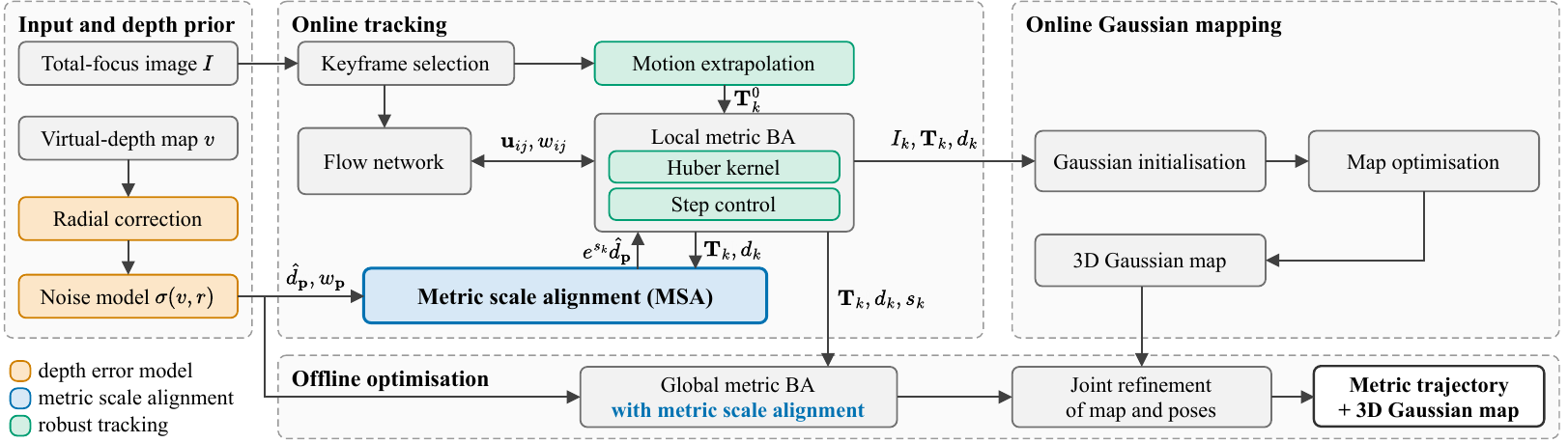}
  \caption{Overview of \method. The online metric tracker estimates the keyframe poses $\T_k$ and inverse depth maps $d_k$ by dense bundle adjustment (BA) using the plenoptic depth prior as metric anchors. A radial correction, metric scale alignment (MSA) and a noise model treat the systematic, per-keyframe and per-pixel errors of the depth prior. Motion extrapolation, a robust kernel and step control keep tracking stable on fast and low-texture stretches. In parallel, the mapper builds a 3D Gaussian map online from the keyframes. After the end of the sequence, a global metric BA with MSA and a joint refinement of map and poses compute a globally consistent metric camera trajectory and Gaussian map.
  }

  \label{fig:overview}
\vspace{-14pt}
\end{figure*}

\section{Related Work}
\label{sec:related}

\textbf{Plenoptic cameras and plenoptic odometry.}
A focused plenoptic camera places a micro-lens array between the main lens and the sensor~\cite{perwass2012single}, and the disparity between neighbouring micro-images gives a depth at textured pixels~\cite{zeller2015probabilistic}.
Calibration makes this depth metric~\cite{zeller2016metric,fleith2024lifcal}.
Direct plenoptic odometry~\cite{zeller2017direct,zeller2018scale} tracks on the raw images and keeps a semi-dense point cloud, with the scale of the trajectory filtered over keyframe estimates.
PRISM-VO~\cite{fleith2026prismvo} adds a depth residual to a sparse photometric bundle adjustment in a marginalised sliding window.
Existing models describe the error of this depth as a distortion that grows with the virtual depth~\cite{zeller2016metric} and as a variance from the matching noise~\cite{zeller2015probabilistic}, which PRISM-VO uses as the weight of its depth residual.

\textbf{Learned dense SLAM and its depth sources.}
DROID-SLAM~\cite{teed2021droid} predicts dense correspondences with their confidences and solves a dense bundle adjustment over a keyframe graph.
Gaussian splatting SLAM systems build a 3D Gaussian map~\cite{kerbl2023gaussians} either on such a tracker~\cite{zhang2025hislam2,sandstrom2025splatslam} or by tracking against the rendered map~\cite{matsuki2024gaussian,keetha2024splatam}.
Depth enters these systems in three forms.
Without a depth source the result is up to scale~\cite{teed2021droid,matsuki2024gaussian}.
With a learned monocular prior, the prior is aligned to the bundle-adjusted depth keyframe by keyframe~\cite{sandstrom2025splatslam,zhang2025hislam2}.
In the joint depth and scale alignment of HI-SLAM2~\cite{zhang2025hislam2} these scales are unconstrained, because the prior has no scale to keep.
With a depth sensor the measurement enters as a per-pixel term and is taken as it is, in RGB-D systems~\cite{teed2021droid,keetha2024splatam} and in the sparse bundle adjustment of PRISM-VO~\cite{fleith2026prismvo}.
The plenoptic depth is metric and carries a scale error that differs between keyframes.
None of the three forms corrects a scale error per keyframe while keeping the metric mean of a measured prior, which metric scale alignment does.

\textbf{Robustness of the bundle adjustment.}
Classical SLAM guards its optimisation: a robust kernel bounds the influence of an outlier measurement~\cite{huber1964robust,engel2018dso,murartal2015orbslam}, and a Levenberg-Marquardt step is accepted only when it lowers the cost~\cite{nocedal2006numerical}.
A new frame starts from a motion model in classical and learned systems alike~\cite{murartal2015orbslam,engel2018dso,teed2021droid,teed2023dpvo}.
The learned dense bundle adjustment of DROID-SLAM~\cite{teed2021droid} and the systems built on it weights the residuals with the predicted confidences alone, damps each step with a predicted term and applies every step without a test.
Correspondences that leave the active set stay in the bundle adjustment with their last predicted confidence.
On low-texture and fast stretches the predicted confidences stay ordinary while the correspondences are wrong, so a bad step is applied and the next correspondences are predicted from the wrong state.
Our tracker returns the two guards to the learned bundle adjustment, a robust kernel on the stored correspondences and an acceptance test on every step.

\section{Method}
\label{sec:method}

Our system reconstructs a metric camera trajectory and a 3D Gaussian map from a single focused plenoptic camera. A total-focus image and a virtual-depth map are computed from the raw image of every frame~\cite{zeller2015probabilistic,fleith2024lifcal}. The depth enters the local and the global dense bundle adjustment (BA) as metric anchors. This way the camera poses and map geometry are optimised at a metric scale. A hierarchical error model treats the prior's systematic bias, per-keyframe scale error and per-pixel noise before and inside the BA.
Three safeguards keep tracking stable on fast and low-texture stretches.

\Cref{fig:overview} shows an overview of the proposed system.
The system runs an online tracker with the metric BA (\cref{sec:tracking}) and an online Gaussian mapper (\cref{sec:mapping}) in parallel.
After the end of the sequence, a global bundle adjustment with joint refinement of map and poses is performed (\cref{sec:global}).
Every projection and back-projection uses the focused plenoptic camera model described in \cref{sec:prelim}.

\subsection{Preliminaries}
\label{sec:prelim}

\paragraph{Focused plenoptic camera.}
A focused plenoptic camera places a micro-lens array (MLA) between the main lens and the sensor capturing a virtual image created by the main lens~\cite{perwass2012single}. Neighbouring micro-images see the virtual image formed by the main lens from slightly different perspectives. Their disparity gives the so-called \emph{virtual depth} $v$ of a point. The virtual depth defines the distance of a virtual image point behind the MLA in units of the MLA-to-sensor distance $B$~\cite{zeller2016metric}. Furthermore, we define $\rho = 1/v$ as the \emph{inverse virtual depth}~\cite{zeller2016metric,fleith2026prismvo}. From the raw image a virtual-depth map and a \emph{total-focus image} $I$ are calculated~\cite{zeller2015probabilistic,fleith2024lifcal}, which are the per-frame input to our system.
We use the camera model of~\cite{zeller2016metric}. An object point has the camera coordinates $\X_C = (x_C, y_C, z_C)^\top$, whose origin lies in the optical centre of the main lens and whose $z$-axis points along the optical axis towards the object space.
The main lens is a thin lens of focal length $f_L$ with the MLA at the distance $b_{L0}$ behind it, so the virtual image of a point with virtual depth $v$ lies at the distance $b_L = b_{L0} + vB$ behind the lens.
The thin-lens equation gives its object distance $z_C(v)$~\cite[Eq.~6.2]{zeller2018thesis}, and the bundle adjustment optimises the inverse depth $d = 1/z_C$:
{\eqsize\small
\begin{equation}
  z_C(v) = \frac{f_L\, b_L}{b_L - f_L},
  \quad
  \rho(d) = \frac{B\,(1 - f_L\, d)}{f_L - b_{L0} + b_{L0} f_L\, d}.
  \label{eq:vdepth}
\end{equation}}%
In the virtual image the point lies at $(x_V, y_V)^\top = (b_L / z_C)\,(x_C, y_C)^\top$~\cite[Eq.~3]{zeller2016metric}.
Its pixel $\pi(\X_C)$ is $(x_V / s_x + c_x,\; y_V / s_y + c_y)^\top$ without distortion, with the pixel size $(s_x, s_y)$ and the principal point $(c_x, c_y)$, and $\pi^{-1}(\mathbf{p}, d)$ back-projects pixel $\mathbf{p}$ at inverse depth $d$.
We use the model with its main-lens distortion terms, radial and tangential terms that act on the MLA plane~\cite{zeller2016metric}, so the pixel shift they cause depends on the depth of the point.

\subsection{Online Tracking}
\label{sec:tracking}

\subsubsection{Metric Tracker}
Following DROID-SLAM~\cite{teed2021droid}, the tracker estimates the keyframe poses $\T_k \in \SE{3}$ and inverse metric depth maps $d_k$ by dense bundle adjustment over an active keyframe graph. The virtual depth prior enters this BA as metric anchors.

\textbf{Keyframe graph.}
For every incoming frame a flow network predicts the optical flow from the last keyframe on the $1/8$ grid. Based on the optical flow, a new frame becomes a keyframe if the mean flow exceeds a predefined threshold $\tau_{\mathrm{kf}} = 2.4$\,px on the grid.
The keyframe graph $\mathcal{G}(\mathcal{V}, \mathcal{E})$ connects keyframes with adequate overlap: each keyframe is connected with the three keyframes before it, and any pair whose mean flow distance under the current poses and depths is below $\tau_{\mathrm{g}} = 16$\,px on the grid.
The system is initialised by BA over the first 12 keyframes, after which the tracker works on the sliding window of the 25 most recent keyframes and keeps at most 48 of their edges active.

\textbf{Reprojection error.}
For every active edge $(i, j)$ the network predicts the optical flow $\mathbf{u}_{ij}$ and confidences $w_{ij}$ from keyframe $i$ to $j$ on the grid. The reprojection error defines the squared difference between the predicted position $\mathbf{p} + \mathbf{u}_{ij}(\mathbf{p})$ of each pixel $\mathbf{p}$ of $i$ in $j$ and its reprojection under the current poses and depths, summed over all edges:
{\eqsize\footnotesize
\begin{equation}
  E_{\mathrm{rep}} = \sum_{(i,j) \in \mathcal{E}} \sum_{\mathbf{p}} \lVert \mathbf{p} + \mathbf{u}_{ij}(\mathbf{p}) - \pi(\T_{ij}\pi^{-1}(\mathbf{p}, d_i(\mathbf{p}))) \rVert^2_{\Sigma_{ij}},
  \label{eq:flow}
\end{equation}}%
where the sums run over the edges $(i,j) \in \mathcal{E}$ and the grid pixels $\mathbf{p}$ of keyframe $i$, $\lVert \cdot \rVert_{\Sigma_{ij}}$ is the Mahalanobis norm with the confidences $w_{ij}(\mathbf{p})$ on the diagonal of $\Sigma_{ij}$, and $\T_{ij}$, $\pi$ and $\pi^{-1}$ are the relative pose, projection and back-projection.

\textbf{Depth residual.}
$E_{\mathrm{rep}}$ is invariant to a joint scaling of all depths and translations, so it estimates poses and depths up to scale.
The depth prior supplies the scale as metric depth measurements at sparse cells: the depth estimation~\cite{zeller2015probabilistic} returns a depth only at textured pixels, so a keyframe typically has a few hundred anchors. Each anchor $\mathbf{p}$ carries the prior inverse depth $\hat{d}_{\mathbf{p}}$, its decoded virtual depth converted through \cref{eq:vdepth}, and a weight $w_{\mathbf{p}}$ (\cref{sec:errmodel}). Let $\mathcal{A}_k$ be the set of the $n_k$ anchors of keyframe $k$. For each anchor $\mathbf{p} \in \mathcal{A}_k$ the BA adds a residual between the prior inverse depth $\hat{d}_{\mathbf{p}}$ and the estimated inverse depth $d_k(\mathbf{p})$:
\begin{equation}
  E_{\mathrm{depth}} = \sum_{k \in \mathcal{V}} \sum_{\mathbf{p} \in \mathcal{A}_k}  w_{\mathbf{p}}\, h\big( \hat{d}_{\mathbf{p}} - d_k(\mathbf{p}) \big),
  \label{eq:anchor}
\end{equation}
where $h$ is the Huber kernel.%

\textbf{Optimisation.}
The flow network and the BA alternate per keyframe as in DROID-SLAM~\cite{teed2021droid}, and every BA call solves
\begin{equation}
  \min_{\T, d}\; E_{\mathrm{rep}}(\T, d) + \lambda E_{\mathrm{depth}}(d)
  \label{eq:ba}
\end{equation}
jointly by Gauss-Newton optimisation with respect to the poses and the inverse depth maps of the keyframes in the optimisation window. The parameter $\lambda = 0.5$ is chosen to weight the depth residual against the reprojection error.
In this joint optimisation, the depth residual pulls the estimated depth of each anchor cell towards its measured metric value, and the reprojection error carries the scale to the poses and the depth cells without an anchor.

\subsubsection{Metric Scale Alignment}
\label{sec:msa}

The depth prior of a keyframe is estimated from a single raw image, so we model all its depths as sharing one scale error, the ratio of prior to true depth.
If the depth map of one frame has such a scale error, \cref{eq:ba} has no variable to absorb it, so the depth residual pulls the estimated depths of that keyframe towards the prior, scale error included.
Weighting the BA terms cannot remove the scale error, but the reprojection error can measure it, because neighbouring keyframes have to agree on the depth of the points they share.
We therefore propose metric scale alignment (MSA), which estimates the scale error of every keyframe from this agreement and removes it from the prior, so that the depth residual pulls each depth to a prior that is consistent with its neighbours.

\textbf{Per-keyframe scale.} We give every keyframe $k$ one scale, a factor $\sigma_k = e^{s_k}$ on the prior inverse depth $\hat{d}_{\mathbf{p}}$, which models the scale error of its prior. The corrected prior of every anchor of the keyframe is thus
\begin{equation}
  \hat{d}_{\mathbf{p}}(s_k) = e^{s_k}\, \hat{d}_{\mathbf{p}}, \qquad \mathbf{p} \in \mathcal{A}_k ,
  \label{eq:shift}
\end{equation}
The depth residual then compares the estimated depth with $\hat{d}_{\mathbf{p}}(s_k)$ at the current $s_k$ in every BA call, and MSA re-estimates $s_k$ before a call as follows.

\textbf{Objective.} MSA estimates the scales $s_k$, collected in $\mathbf{s}$, on the cost of \cref{eq:ba} with the poses $\T$ held fixed at their current values:
\begin{equation}
  \begin{aligned}
    \mathbf{s}^{*} = \operatorname*{arg\,min}_{\mathbf{s}}\;\; & \Big[ \min_{d}\; E_{\mathrm{rep}}(\T, d) + \lambda E_{\mathrm{depth}}(d, \mathbf{s}) \Big] \\
    \text{s.t.}\;\; & |s_k| \le c_k,\;\; \sum_k \frac{n_k}{c_k^2} s_k = 0 ,
  \end{aligned}
  \label{eq:scale}
\end{equation}
where $E_{\mathrm{depth}}(d, \mathbf{s})$ is \cref{eq:anchor} with the corrected priors of \cref{eq:shift}.
The first constraint bounds the scale error of keyframe $k$ by $c_k$, which models the quality of its prior.
The second constraint sets the weighted mean of the scales to zero, a mean factor $e^{0} = 1$ on the depth prior, with weights $n_k / c_k^2$, the inverse variances of the keyframes' estimates.
This constraint keeps the result metric: after the calibration of its shared error the scale errors of the keyframes have zero mean up to the calibration residual, so the mean scale of the prior is the metric scale.

\textbf{Solution.} MSA solves \cref{eq:scale} for the log scale error $s_k$ of every keyframe with one linearised step.
The cost is linearised at the current depth estimates and the depths are eliminated by the Schur complement, as in the joint depth-scale alignment of HI-SLAM2~\cite{zhang2025hislam2},
but MSA estimates only the scales from this step.
For every anchor $\mathbf{p}$ the elimination compares the corrected prior $\hat{d}_{\mathbf{p}}(s_k)$ with the reprojection-only inverse depth $d^{\mathrm{rep}}_k(\mathbf{p})$, which to first order leaves one cost per keyframe:
\begin{equation}
  \begin{aligned}
    &E_k(s_k) = \sum_{\mathbf{p} \in \mathcal{A}_k} q_{\mathbf{p}} \big(s_k - \hat{s}_{\mathbf{p}}\big)^2, \\
    &\hat{s}_{\mathbf{p}} = \ln \frac{d^{\mathrm{rep}}_k(\mathbf{p})}{\hat{d}_{\mathbf{p}}},
    \quad
    d^{\mathrm{rep}}_k(\mathbf{p}) = d_k(\mathbf{p}) - \frac{g_{\mathbf{p}}}{C_{\mathbf{p}}} ,
  \end{aligned}
  \label{eq:reduced}
\end{equation}
where $d^{\mathrm{rep}}_k(\mathbf{p})$ is the inverse depth after one optimisation step of $E_{\mathrm{rep}}$ alone at the current poses, with $g_{\mathbf{p}}$ and $C_{\mathbf{p}}$ the gradient and curvature of $E_{\mathrm{rep}}$ with respect to the pixel's inverse depth.
It is the reference because the last BA call pulled $d_k(\mathbf{p})$ towards the prior, scale error included, which the step of $E_{\mathrm{rep}}$ alone undoes to first order.
The weight $q_{\mathbf{p}}$ is the inverse variance of the anchor's log scale error $\hat{s}_{\mathbf{p}}$ and is large only where both the anchor and the reprojection error constrain the depth.
To handle outliers, MSA takes the weighted median of $\hat{s}_{\mathbf{p}}$, and then imposes the two constraints:
\begin{equation}
  \bar{s}_k = \operatorname*{wmed}_{\mathbf{p} \in \mathcal{A}_k}\big( \hat{s}_{\mathbf{p}} ; q_{\mathbf{p}} \big),
  \quad
  s_k = \operatorname{clip}(\bar{s}_k - \mu, -c_k, c_k),
  \label{eq:scalesol}
\end{equation}
The clip imposes the bound $c_k$, and $\mu$ is one common shift of all scales so that the weighted mean of the clipped scales is zero, the second constraint of \cref{eq:scale}.

\subsubsection{Error Model of the Plenoptic Depth Prior}

\label{sec:errmodel}
MSA handles per-frame depth prior error, in this subsection, we apply a radial correction to reduce the systematic error before the anchors are formed and a noise model for per-pixel noise as weight $w_{\mathbf{p}}$ of the depth residual.

\textbf{Systematic radial correction.}
On both cameras the decoded virtual depth $v$~\cite{zeller2015probabilistic,fleith2026lifmcr} is too far towards the image edge: within one depth band, $v$ from 3.5 to 4.8, the median relative depth error (the logarithm of prior over reference depth) is within 3\% at the image centre and 14--22\% beyond about 1200\,px from the principal point.
The reference is a multi-view reconstruction scaled to the motion-capture trajectory.
It varies within a keyframe, so neither MSA nor one factor on all depths can absorb it.
Target-based calibration derives a depth distortion that grows with $v$ from the main-lens distortion~\cite{zeller2016metric}.
Our reference points instead show a shift in $v$ that is the same at every $v$, which field curvature predicts~\cite{hecht2002optics}, and adding a term that grows with $v$ does not reduce the held-out depth error.
We therefore read the radial error as field curvature and shift the virtual depth before the anchors are formed,
\begin{equation}
  v \leftarrow v - (\alpha_0 + \alpha_1 r^2),
  \label{eq:vdist}
\end{equation}
where $r$ is the distance of the pixel from the principal point in units of half the image width, and the coefficients $\alpha_0$ and $\alpha_1$ are fitted once per camera to the reference points.

\textbf{Per-pixel noise model.}
The correction removes the systematic mean error at each radius $r$, but not the spread of single pixels around this mean, which can only enter as a per-pixel weight.
PRISM-VO~\cite{fleith2026prismvo}, which uses the same depth maps as we do, weights each pixel by the inverse of the variance that the depth estimator gives~\cite{zeller2015probabilistic}, which accounts only for matching noise, whereas the spread grows about five times from the image centre to the edge at one virtual depth and also grows towards far depth, so the estimator's variance trusts edge pixels more than their accuracy warrants.
We therefore model the standard deviation $\sigma$ of the corrected virtual depth per camera as
\begin{equation}
  \sigma^2(v, r) = \big( \alpha_2\, (1 + \alpha_3\, r^2) \big)^2 + \big( \alpha_4\, v^{-6} \big)^2 .
  \label{eq:sigma}
\end{equation}
where $v$ and $r$ are the corrected virtual depth and the radius of the pixel, $\alpha_2$ scales the first summand, $\alpha_3$ sets its growth with the radius and $\alpha_4$ scales the second summand.
The first summand's independence of $v$ is our own derivation from the micro-lens matching, whose baseline grows with $v$~\cite{zeller2016metric,zeller2015probabilistic}.
The prior is much less accurate at far depth than the first summand predicts, so the second summand adds an empirical term that grows steeply towards far depth, where $z_C(v)$ approaches its pole and a fixed error in $v$ becomes a large depth error.

\subsubsection{Robust Tracking}
\label{sec:robust}
On fast and low-texture stretches the local BA starts far from the solution and receives unreliable correspondences, so we apply three safeguards, one at each stage of a BA call: motion extrapolation supplies the initial pose of a new keyframe, a robust kernel bounds the influence of the stored correspondences on the cost, and step control rejects a step that raises the reprojection residual beyond a margin.

\textbf{Motion extrapolation.}
Without extrapolation a new keyframe starts at the pose of the last keyframe, so on fast stretches the local BA has to cover a large motion in a few steps.
On low texture the network's correspondences are unreliable while their confidence stays ordinary.
We therefore start a new keyframe $k$ at the pose extrapolated from the motion between the two previous keyframes with a constant-velocity model~\cite{teed2023dpvo,teed2021droid,engel2018dso,murartal2015orbslam}, $\T_k^{0} = \exp\big( \kappa \log(\T_{k-1} \T_{k-2}^{-1}) \big)\, \T_{k-1}$, with $\exp$ and $\log$ on $\SE{3}$,
where $\kappa$ is the number of frames from keyframe $k-1$ to $k$ over the number from $k-2$ to $k-1$, capped at three.
The BA then corrects only the change of the motion.

\textbf{Bounded pull of stored edges.}
Edges that leave the set of at most 48 active edges by age or budget stay in the BA with their last predicted correspondences and confidences, the stored correspondences.
A stored correspondence is not re-predicted, so it may be wrong from the start or outdated by the moving poses.
It then pulls with the squared error of \cref{eq:flow}, which grows without bound: on a blank stretch of one of our bad runs the residual of the stored correspondences was 0.09\,px in the calls before the divergence and 6.4\,px in the calls after it.
We therefore apply a Huber kernel with threshold $\tau_{\mathrm{s}} = 0.3$\,px on the grid to the reprojection error of the stored correspondences, which multiplies their stored confidence by $\min(1, \tau_{\mathrm{s}} / \epsilon)$, where $\epsilon$ is the length of the correspondence's reprojection residual at the poses and depths before the call, so beyond $\tau_{\mathrm{s}}$ the pull no longer grows with the error.

\textbf{Step control.}
A dense BA that accepts every step can diverge from a single bad one, because the next correspondences are then predicted by the network~\cite{teed2021droid} from a wrong state.
We therefore test every step of the local BA on the mean reprojection residual of the call's correspondences, weighted by their confidences, computed before and after the step.
A step is rejected if the residual after it is markedly larger than before, poses and depths return to their state before the step, and the call is retried with shorter steps.
After three consecutive rejected calls, the next call moves only the two newest keyframes untested, so that tracking continues while the older keyframes keep their state.

\subsection{Online Gaussian Mapping}
\label{sec:mapping}

The mapper maintains a 3D Gaussian map~\cite{kerbl2023gaussians} and updates it once the tracker has processed a keyframe, from the keyframe's total-focus image, pose and BA depth upsampled to the image resolution.
Every pixel with valid depth is back-projected with $\pi^{-1}$ and the keyframe pose, the points are randomly downsampled by a factor $\psi$, and each selected point becomes one Gaussian with its mean at the point, its colour from the pixel, its scale $\mathbf{S}_i$ as the average distance to its three nearest neighbours, and an initial opacity of 0.5, lowered where the BA depth is steep.
The map is then optimised for 10 iterations on the keyframes $\mathcal{K}$ of the mapper's own window of the 11 most recent keyframes and two random keyframes outside it, with the loss
\begin{equation}
  \begin{aligned}
    L_{\mathrm{map}} &= \lambda_c L_c + \lambda_s L_s \\
    &= \lambda_c \sum_{k \in \mathcal{K}} \big\lVert \hat{I}_k - I_k \big\rVert_1 + \lambda_s \sum_{i} \big\lVert \mathbf{S}_i - \bar{S}_i \mathbf{1} \big\rVert_1,
  \end{aligned}
  \label{eq:lmap}
\end{equation}
where $\hat{I}_k$ is the image rendered and $\bar{S}_i$ the mean of $\mathbf{S}_i$, so $L_c$ is the photometric error and $L_s$ penalises slender Gaussians. Densification and pruning are interleaved with the optimisation, with periodic resets of the opacity.

\subsection{Global Bundle Adjustment and Refinement}
\label{sec:global}

\textbf{Global metric BA.}
The tracker optimises a keyframe only while it is inside the sliding window, so the pose error accumulates along the sequence and revisited places are not connected.
After the last frame, the global BA therefore rebuilds the keyframe graph over all keyframes as in DROID-SLAM~\cite{teed2021droid}, with edges between keyframes of adequate overlap (\cref{sec:tracking}) wherever they lie in the sequence.
The flow network and the BA then alternate on this graph, and every BA call minimises \cref{eq:ba} over the poses and inverse depths of all keyframes.
Only the pose of the first keyframe is fixed: a second fixed pose would tie the absolute scale to the tracker's translation between the two, and with one $E_{\mathrm{rep}}$ leaves the scale free for the depth prior alone to set.
Metric scale alignment (MSA, \cref{sec:msa}) runs before every BA call with the constraints of \cref{eq:scale} taken over all keyframes, so the absolute scale of the result is the mean scale of the priors of the whole sequence.
Global BA steps also pass the step control of the tracker, with a tighter margin.

\textbf{Joint refinement.}
The global BA moves the keyframes away from the poses at which the online map was built, so the Gaussians created from each keyframe are first transformed rigidly by its pose change.
The Gaussians and the keyframe poses are then optimised jointly over all keyframes, as in HI-SLAM2~\cite{zhang2025hislam2}, with a photometric loss of an L1 and an SSIM term~\cite{kerbl2023gaussians}.
This loss is invariant to a joint scaling of map and poses, so the refinement keeps the absolute scale of the global BA (\cref{tab:ablation}).

\section{The LiFLab Dataset}
\label{sec:liflab}

\begin{figure*}[t]
  \centering
  \includegraphics[width=\textwidth]{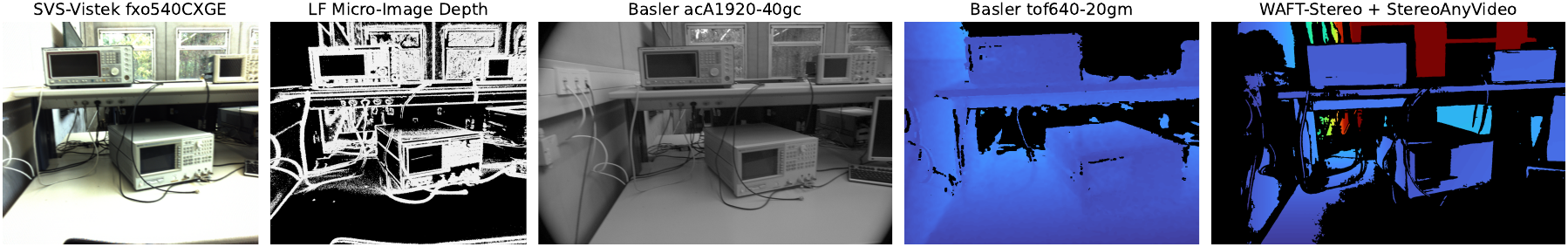}
  \caption{\textbf{Example images of LiFLab.} From left to right: the total-focus image and the micro-image depth of the plenoptic camera, one grey-scale stereo image, the ToF depth, and the stereo depth of WAFT-Stereo and StereoAnyVideo used to check the ToF depth.}
  \label{fig:suppl_liflab_sensors}
\end{figure*}

\paragraph{Recording.}
The dataset, LiFLab, is recorded with a hand-held rig of four sensors.
A Raytrix R25 plenoptic camera with a 13.3\,mm main lens records raw images, from which total-focus images of $2660 \times 2300$ px are computed.
Two Basler acA1920-40gc cameras 115\,mm apart record grey-scale images of $1920 \times 1200$ px.
A Basler ToF640 time-of-flight (ToF) camera records range images of $640 \times 480$ px.
One hardware trigger exposes all four sensors at 10\,Hz, and the frames are paired by trigger.
We select four indoor sequences of 512 to 916 frames (51 to 91\,s) with path lengths of 19 to 83\,m.
Two of them follow the same 6\,m by 4\,m loop in opposite directions, one crosses a second room, and one walks along a 23\,m corridor into a third room.
We record indoors, where ToF cameras work best: ambient light at the wavelength of their light source causes false measurements~\cite{foix2011tof}, and strong sunlight overwhelms them~\cite{zollhofer2019rgbd}.
On our outdoor test recordings fewer than 1\,\% of the ToF pixels pass the confidence threshold given below, against 41 to 45\,\% indoors.
The dataset will be released. \Cref{fig:suppl_liflab_sensors} shows an example of one frame.

\paragraph{Calibration and ground truth.}
The plenoptic camera is calibrated with LiFCal~\cite{fleith2024lifcal} on sequences of an ArUco marker board, as for LiFMCR.
The stereo and ToF cameras are calibrated to it by one bundle adjustment over the board detections of all four sensors.
The pose ground truth is the COLMAP~\cite{schonberger2016sfm} reconstruction of the stereo pair with the calibrated intrinsics fixed and the metric scale set by the calibrated baseline.
It gives the pose of the left stereo camera.
The depth ground truth is the ToF depth on the pixels whose confidence is at least 5000.
We checked it against an independent stereo depth of the grey-scale pair, computed with WAFT-Stereo~\cite{wang2026waftstereo} and kept where it agrees with StereoAnyVideo~\cite{jing2025stereoanyvideo}.
The two depths agree closely where both are valid, so we take the ToF depth, which covers every frame, as the ground truth.
To our knowledge it is the first dataset on which the depth of a plenoptic SLAM map can be evaluated.
The plenoptic sequence datasets LiFMCR~\cite{fleith2026lifmcr} and SSPVO~\cite{zeller2018sspvo} give poses from a motion-capture system and from loop closure but no depth, and the light-field video set KULFR8~\cite{javidi2024kulfr8} gives neither.
Depth ground truth from a stereo pair, a ToF camera, a lidar or an RGB-D camera exists for single light-field shots only~\cite{lasheras2025single,pertuz2018focus,labussiere2023blur,hazirbas2018ddff}.

\paragraph{Difficulty.}
The sequences are harder than those of LiFMCR.
The camera moves at a median speed of 0.36 to 0.96\,m/s and turns at 12 to 20\,$^\circ$/s, against 0.06 to 0.18\,m/s and 6 to 15\,$^\circ$/s on the LiFMCR sequences of \cref{tab:lifmcr,tab:hard}, over paths of 19 to 83\,m against 3.5 to 13\,m.
Instead of object-centred scenes, the recordings cover whole rooms, and Lab4 includes a U-turn corridor.
The walls and floors are blank and the images are exposed for 6\,ms at 20\,dB gain.
The two metric methods, \method and PRISM-VO, have an average $\Sim{3}$ T more than ten times their LiFMCR values (\cref{tab:liflab_pose_bottom} against \cref{tab:lifmcr}).

\section{Experiments}
\label{sec:exp}

\begin{table*}[t]
\vspace{-6pt}
\centering
\caption{Trajectory and map accuracy on 7 LiFMCR scenes used in PRISM-VO. Input: I, the image, I+D, the image with the depth.}
\label{tab:lifmcr}
\vspace{-8pt}
\footnotesize
\setlength{\tabcolsep}{2.2pt}
\renewcommand{\arraystretch}{1.1}
\newcommand{\hc}[1]{\multicolumn{1}{c}{#1}}
\begin{tabular}{l l rrrrrrr rr rrr}
\toprule
& & \multicolumn{7}{c}{$\Sim{3}$ T$\downarrow$ (mm) per scene} & \multicolumn{2}{c}{Average} & \multicolumn{3}{c}{Rendering} \\
\cmidrule(lr){3-9} \cmidrule(lr){10-11} \cmidrule(lr){12-14}
Method & Input & \hc{01} & \hc{02} & \hc{03} & \hc{04} & \hc{05} & \hc{06} & \hc{07} & \hc{$\Sim{3}$ T$\downarrow$} & \hc{R$\downarrow$} & \hc{PSNR$\uparrow$} & \hc{SSIM$\uparrow$} & \hc{LPIPS$\downarrow$} \\
\midrule
DSO & I & 59.32 & 112.56 & 326.70 & 150.89 & 239.16 & 543.90 & 253.36 & 240.84 & 70.64 & -- & -- & -- \\
ORB-SLAM3 & I & 271.24 & 316.78 & 123.20 & 261.02 & 121.64 & 773.65 & 225.55 & 299.01 & 58.92 & -- & -- & -- \\
DPVO & I & 607.44 & 356.60 & 169.23 & 268.47 & 219.66 & 704.67 & 5.87 & 333.13 & 25.61 & -- & -- & -- \\
MonoGS & I & 709.22 & 158.95 & 362.98 & 65.73 & 271.46 & 564.40 & 192.23 & 332.14 & 77.27 & 18.81 & 0.683 & 0.441 \\
SEGS-SLAM & I & 453.55 & 7.02 & 20.48 & 4.76 & 46.17 & 808.55 & 6.74 & 192.47 & 26.93 & \second{27.32} & 0.850 & \second{0.167} \\
Photo-SLAM & I & 245.83 & 6.59 & 7.42 & 5.58 & 4.78 & 10.64 & 56.92 & 48.25 & 14.91 & 17.04 & 0.617 & 0.373 \\
\addlinespace[2pt]
PRISM-VO & I+D & 41.66 & 57.81 & 38.34 & 10.53 & 9.32 & 12.21 & 110.87 & \second{40.11} & \second{4.69} & -- & -- & -- \\
DROID-SLAM & I+D & \second{7.53} & \second{3.08} & \second{6.33} & \second{3.35} & 7.46 & 804.67 & \second{5.13} & 119.65 & 22.18 & -- & -- & -- \\
HI-SLAM2 & I+D & 746.98 & 3.89 & 6.41 & 3.65 & \second{4.34} & \second{8.42} & 5.39 & 111.30 & 22.01 & 26.56 & \second{0.880} & \second{0.167} \\
VarSplat & I+D & 886.79 & 303.94 & 16.35 & 61.47 & 327.77 & 816.18 & 305.14 & 388.23 & 85.23 & 23.81 & 0.760 & 0.287 \\
SplaTAM & I+D & 704.06 & 136.61 & 83.51 & 55.20 & 67.55 & 811.89 & 113.92 & 281.82 & 32.76 & 18.66 & 0.632 & 0.448 \\
\midrule
\textbf{\method} & I+D & \first{2.74} & \first{1.54} & \first{1.61} & \first{1.04} & \first{2.95} & \first{2.67} & \first{2.19} & \first{2.11} & \first{0.84} & \first{31.24} & \first{0.941} & \first{0.096} \\
\bottomrule
\end{tabular}
\vspace{-14pt}
\end{table*}

\subsection{Experimental Setup}
\label{sec:setup}

\textbf{Datasets.}
We evaluate our method on three datasets. LiFMCR~\cite{fleith2026lifmcr} was recorded with two Raytrix R32 focused plenoptic cameras, with 6-DoF ground-truth (GT) poses from a Vicon motion-capture system for every frame.
Following~\cite{fleith2026prismvo}, we use the same 7 indoor scenes, and we use 6 hard sequences to test robustness (\cref{sec:hard}).
The SSPVO dataset~\cite{zeller2018sspvo} tests the transfer to another camera: 11 indoor and outdoor sequences recorded with a Raytrix R5, each of which returns to its start.
We further record LiFLab, a new dataset with a Raytrix R25, a stereo pair of grey-scale cameras and a time-of-flight camera, with pose and depth GT.
To our knowledge it is the first dataset on which the depth of a plenoptic SLAM map can be evaluated.
Its recording and ground truth are described in \cref{sec:liflab}, and the results are given in \cref{sec:liflab_results}.

\textbf{Baselines.}
We compare with the plenoptic visual odometry PRISM-VO~\cite{fleith2026prismvo}, the monocular methods DSO~\cite{engel2018dso}, ORB-SLAM3~\cite{campos2021orbslam3} and DPVO~\cite{teed2023dpvo}, the dense SLAM DROID-SLAM~\cite{teed2021droid} and the Gaussian splatting SLAM systems HI-SLAM2~\cite{zhang2025hislam2}, SEGS-SLAM~\cite{wen2025segsslam}, VarSplat~\cite{tran2026varsplat}, SplaTAM~\cite{keetha2024splatam}, Photo-SLAM~\cite{huang2024photoslam} and MonoGS~\cite{matsuki2024gaussian}.
The monocular methods run on total-focus images rendered by a central projection through the main-lens centre, which emulates a pinhole camera~\cite{fleith2026prismvo}, and the methods with a depth input receive the plenoptic depth.
On SSPVO we also compare with SPO~\cite{zeller2018scale}, and DPVO and DSO run on cropped monocular images as in~\cite{fleith2026prismvo}.

\textbf{Protocol.}
We report the absolute pose error over the full trajectory as the translational RMSE T (mm) on $\Sim{3}$ and $\SE{3}$ and the rotational RMSE R ($^\circ$) after aligning the estimated trajectory to the ground truth.
Map quality is measured as PSNR, SSIM and LPIPS of the rendered frames.
On SSPVO we use the four metrics and precision thresholds of~\cite{fleith2026prismvo}.
We run \method with 3 seeds per sequence and 10 on the hard sequences, and report the mean over seeds.
In all tables values per column are marked \rankchip{rankfirst}{first} and \rankchip{ranksecond}{second}.

\subsection{Trajectory and Map Accuracy on LiFMCR}
\label{sec:results}

\begin{table}[t]
\centering
\caption{Metric accuracy of $\SE{3}$ translational RMSE (mm) on the sequences of \cref{tab:lifmcr} (top) and the hard sequences of \cref{tab:hard} (bottom; B: Bike, S: Skeleton, L / R: left / right camera).}
\label{tab:se3}
\vspace{-8pt}
\scriptsize
\setlength{\tabcolsep}{1pt}
\newcommand{\hc}[1]{\multicolumn{1}{c}{#1}}
\begin{tabular*}{\columnwidth}{@{\extracolsep{\fill}} l rrrrrrr r @{}}
\toprule
Scene & \hc{01} & \hc{02} & \hc{03} & \hc{04} & \hc{05} & \hc{06} & \hc{07} & \hc{Avg.} \\
\midrule
PRISM-VO & 50.85 & 139.42 & 37.33 & 25.91 & 10.63 & 145.83 & 184.04 & 84.86 \\
\textbf{\method} & \first{3.85} & \first{1.85} & \first{2.18} & \first{2.14} & \first{3.07} & \first{26.11} & \first{10.25} & \first{7.06} \\
\midrule
\end{tabular*}
\begin{tabular*}{\columnwidth}{@{\extracolsep{\fill}} l rrrrrr r @{}}
Hard & \hc{B03\,L} & \hc{B03\,R} & \hc{S01\,L} & \hc{S01\,R} & \hc{S02\,L} & \hc{S02\,R} & \hc{Avg.} \\
\midrule
PRISM-VO & 228.52 & 495.95 & 515.55 & 674.90 & 109.49 & 459.41 & 413.97 \\
\textbf{\method} & \first{1.96} & \first{1.44} & \first{10.63} & \first{25.89} & \first{5.30} & \first{24.07} & \first{11.55} \\
\bottomrule
\end{tabular*}
\vspace{-14pt}
\end{table}

The shape error, $\Sim{3}$ T in \cref{tab:lifmcr}, has two parts: the scenes on which a method loses the shape of the trajectory and its error on the scenes it keeps.
A scene counts as lost from 25\,mm $\Sim{3}$ T, the bad-run threshold of \cref{tab:ablation}, and every baseline loses at least one.
DROID-SLAM and HI-SLAM2 lose one scene each (805 and 747\,mm), Photo-SLAM and SEGS-SLAM two and three, and these four keep their other scenes at 3.08 to 20.48\,mm.
PRISM-VO keeps three scenes at 9.32 to 12.21\,mm and loses the other four at 38.34 to 110.87\,mm.
It optimises the trajectory only inside a marginalised window~\cite{fleith2026prismvo}, so we read this error as window drift.
DSO, ORB-SLAM3, DPVO, MonoGS, VarSplat and SplaTAM lose six or all seven scenes.
\method keeps all seven scenes at 1.04 to 2.95\,mm, the lowest value on each.
It holds a metric anchor in every keyframe, so there is no scale to drift, and its global BA connects the keyframes across the whole sequence.

The metric scale, $\SE{3}$ T in \cref{tab:se3}, comes from the same decoded depth for PRISM-VO and \method, so the gap between 10.63 to 184.04\,mm and 1.85 to 26.11\,mm per scene lies in the treatment of its error.
PRISM-VO weights each depth residual by the inverse variance of the depth estimator~\cite{fleith2026prismvo}, which cancels noise but not an error shared by a whole frame or a whole camera.
\method calibrates the camera-wide bias once, corrects the per-keyframe scale error online that keeps the prior's absolute scale, and weights only the noise per pixel.

The map follows the poses, since Gaussians optimised against the images at wrong poses blur.
SplaTAM, VarSplat and MonoGS lose the shape and render 7 to 13\,dB below \method.
\method initialises every Gaussian from the metric BA depth at its keyframe pose and refines poses and map jointly at the end, so the same runs give the metric trajectory and the best rendering.

\subsection{Trajectory Accuracy on Hard Sequences}
\label{sec:hard}
To test robustness, we select three pairs of hard sequences from LiFMCR.
The difficulty mainly results from short stretches where the camera faces large blank surfaces such as walls and ceilings and in places moves two to four times faster than usual.
\begin{table}[t]
\centering
\caption{Trajectory accuracy on the hard LiFMCR sequences (\cref{sec:hard}). B: Bike, S: Skeleton, L / R: left / right camera, columns as in \cref{tab:lifmcr}. For \method on S02\,L, S01\,R and S02\,R, 18 runs were made and the 10 with the lowest $\SE{3}$ T are reported. None of these 18 runs has a $\Sim{3}$ T above 25\,mm.}
\label{tab:hard}
\vspace{-8pt}
\scriptsize
\setlength{\tabcolsep}{1pt}
\renewcommand{\arraystretch}{1.1}
\newcommand{\hc}[1]{\multicolumn{1}{c}{#1}}
\begin{tabular*}{\columnwidth}{@{\extracolsep{\fill}} l rrrrrr rr @{}}
\toprule
& \multicolumn{6}{c}{$\Sim{3}$ T$\downarrow$ (mm) per trajectory} & \multicolumn{2}{c}{Average} \\
\cmidrule(lr){2-7} \cmidrule(lr){8-9}
Method & \hc{B03\,L} & \hc{B03\,R} & \hc{S01\,L} & \hc{S01\,R} & \hc{S02\,L} & \hc{S02\,R} & \hc{$\Sim{3}$ T$\downarrow$} & \hc{R$\downarrow$} \\
\midrule
DSO & 211.58 & 171.12 & 394.05 & 530.95 & 287.32 & 510.03 & 350.84 & 42.88 \\
DPVO & \second{3.06} & \second{1.67} & \second{5.77} & 132.65 & 423.60 & 434.91 & 166.94 & 13.65 \\
MonoGS & 176.25 & 156.80 & 629.86 & 591.91 & 585.66 & 493.68 & 439.02 & 102.03 \\
SEGS-SLAM & 10.76 & 17.33 & 764.63 & 812.51 & 721.19 & 692.57 & 503.17 & 71.23 \\
Photo-SLAM & 8.38 & 159.67 & 11.53 & 10.91 & 135.88 & 553.41 & 146.63 & 22.87 \\
\addlinespace[2pt]
PRISM-VO & 160.51 & 160.56 & 403.87 & 399.05 & 105.48 & 411.26 & 273.46 & 23.79 \\
DROID-SLAM & 4.91 & 3.58 & 760.08 & 804.68 & 702.90 & 696.84 & 495.50 & 74.37 \\
HI-SLAM2 & 4.77 & 2.72 & 8.46 & \second{8.49} & \second{12.41} & \second{9.95} & \second{7.80} & \second{2.28} \\
VarSplat & 302.28 & 237.16 & 824.93 & 812.12 & 787.16 & 621.18 & 597.47 & 126.13 \\
SplaTAM & 276.59 & 112.31 & 798.68 & 807.03 & 703.05 & 722.85 & 570.09 & 78.30 \\
\midrule
\textbf{\method} & \first{1.64} & \first{1.42} & \first{3.92} & \first{2.73} & \first{4.73} & \first{7.11} & \first{3.59} & \first{0.73} \\
\bottomrule
\end{tabular*}
\vspace{-1pt}
\end{table}

These stretches leave few correspondences and few anchors, so a tracker has to take a step on almost no signal.
The sparse trackers lose their few hundred points on the blank wall and with them the pose: DSO loses all six trajectories, SEGS-SLAM and Photo-SLAM four and three of six.
The learned trackers DPVO and DROID-SLAM take every BA step~\cite{teed2023dpvo,teed2021droid}, and DROID-SLAM also keeps the stored correspondences at their last weight, so one wrong step compounds and they lose three and four trajectories.
SplaTAM, VarSplat and MonoGS align to a rendered map that has no gradient on a blank wall, and PRISM-VO drifts inside its marginalised window with nothing after it to undo the error, so all four lose all six trajectories.
HI-SLAM2 alone keeps the shape on all six, at 1.4 to 3.1 times our error.
In contrast, \method tracks reliably with the proposed robust guards.

\subsection{Trajectory Accuracy  on SSPVO}
\label{sec:sspvo}

\begin{figure}[t]
\centering
\includegraphics[width=\columnwidth]{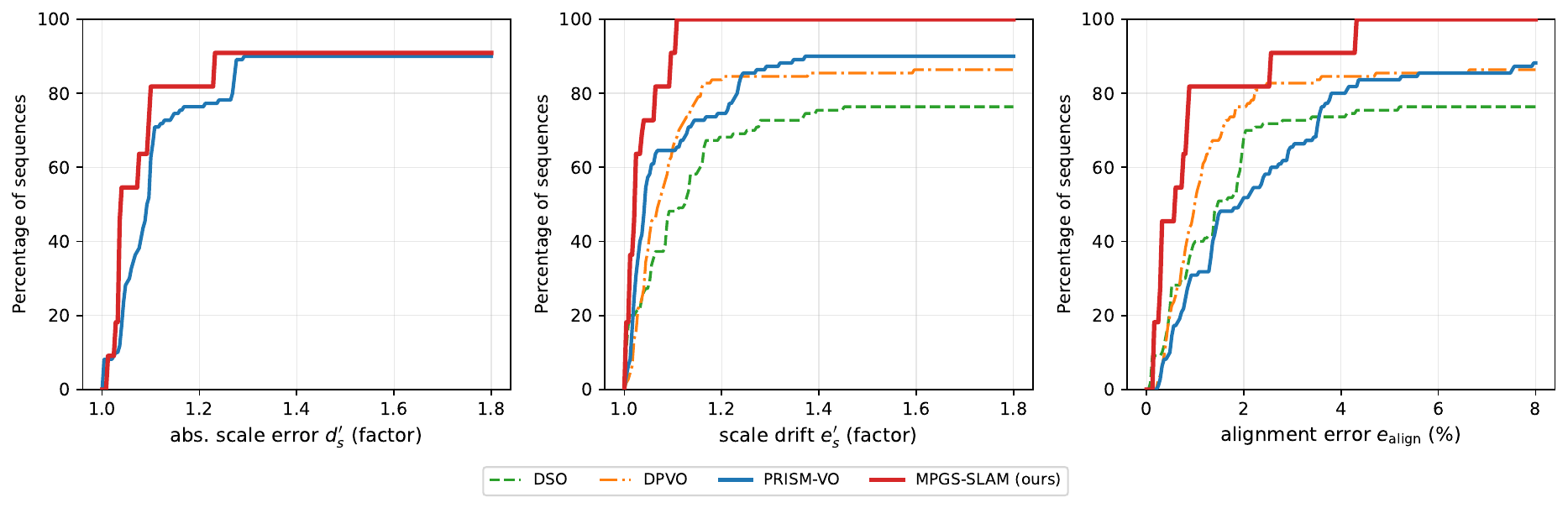}
\caption{Cumulative precision of the 11 sequences for $d_s'$, $e_s'$ and $e_{\mathrm{align}}$ (\cref{tab:sspvo_vo_precision})}
\label{fig:sspvo_cumulative}
\vspace{-14pt}
\end{figure}

On SSPVO, \method reaches the high-precision class on the most sequences in all four metrics, tied with PRISM-VO in rotation (\cref{tab:sspvo_vo_precision,fig:sspvo_cumulative}).
All four metrics compare a $\Sim{3}$ fit to the start of a loop of 25 to 274\,m with one to its end~\cite{zeller2018sspvo}, so they measure the drift accumulated over the whole sequence.
SPO and PRISM-VO estimate the scale of each window from the depth of the points currently in range~\cite{zeller2018scale,fleith2026prismvo}, so when the scene recedes the window's scale floats and the drift adds up along the loop.
Our MSA bounds the scale error of every keyframe and holds the mean over all keyframes at zero, in the global BA over the whole sequence, so the scale at the end of the loop is tied to the scale at its start.
Both baselines are odometry with a marginalised window, so their pose error accumulates over the loop as well.
Our global BA connects keyframes wherever they overlap, start and end included, which removes most of the accumulated drift.
On this camera the depth noise grows from 2\,\% below 1\,m to 46\,\% beyond 10\,m, so a system that enters the depth as a measurement lets this noise into the geometry.
The noise model of \method weights far anchors down and MSA bounds the scale of each keyframe, so far depth pulls little.
Both PRISM-VO and \method recover the absolute scale within 30\,\% on 10 of 11 sequences.
As \cref{fig:sspvo_cumulative} shows, \method outperforms DSO and DPVO running on monocular images.

\begin{table}[t]
\centering
\caption{Tracking on SSPVO~\cite{zeller2018sspvo}.
Number of the 11 sequences with scale drift $e_s'$ below $1.05 / 1.1 / 1.3$, alignment error $e_{\mathrm{align}}$ below $1 / 2 / 4\,\%$, rotation error $e_r$ below $1 / 2 / 4^\circ$ and absolute scale error $d_s'$ below $1.05 / 1.1 / 1.3$.
Input as in \cref{tab:lifmcr}.}
\label{tab:sspvo_vo_precision}
\vspace{-8pt}
\scriptsize
\setlength{\tabcolsep}{3pt}
\begin{tabular}{l cccc}
\toprule
Method           & $e_s'$ & $e_{\mathrm{align}}$ & $e_r$ & $d_s'$ \\
\midrule
SPO              & $\second{7}/\second{8}/9$ & $2/\second{6}/\second{9}$ & $\second{3}/7/8$ & $\second{5}/7/\second{9}$ \\
PRISM-VO         & $\second{7}/7/\second{10}$ & $\second{4}/\second{6}/\first{10}$ & $\first{6}/\second{8}/\second{10}$ & $\second{5}/\second{8}/\first{10}$ \\
\midrule
\textbf{\method} & $\first{8}/\first{10}/\first{11}$ & $\first{9}/\first{9}/\first{10}$ & $\first{6}/\first{9}/\first{11}$ & $\first{6}/\first{9}/\first{10}$ \\
\bottomrule
\end{tabular}
\vspace{-8pt}
\end{table}

\subsection{Results on LiFLab}
\label{sec:liflab_results}

\paragraph{Protocol.}
Every method runs with 3 seeds per sequence and the tables report the mean.
The methods with a depth input receive the raw plenoptic depth.
Pose and rendering evaluation follow \cref{sec:setup}.
Depth is scored on the keyframes against the ToF depth, using the rendered depth of a method where it renders one and its bundle-adjustment depth otherwise, as for DROID-SLAM.
The metrics are the absolute relative error (AbsRel), the RMSE and MAE in metres, and the fraction of pixels whose depth is within a factor of $1.25$, $1.25^2$ and $1.25^3$ of the ground truth.
We report them raw, with the metric depth as estimated, and median-scaled, with the depth of each frame multiplied by the median ratio of ground truth to estimate.
We report only the methods that output a dense depth, so the sparse methods DSO, ORB-SLAM3, DPVO and PRISM-VO are left out.

\begin{figure*}[p]
  \centering
  \vspace{-10pt}
  \includegraphics[height=0.9\textheight,keepaspectratio]{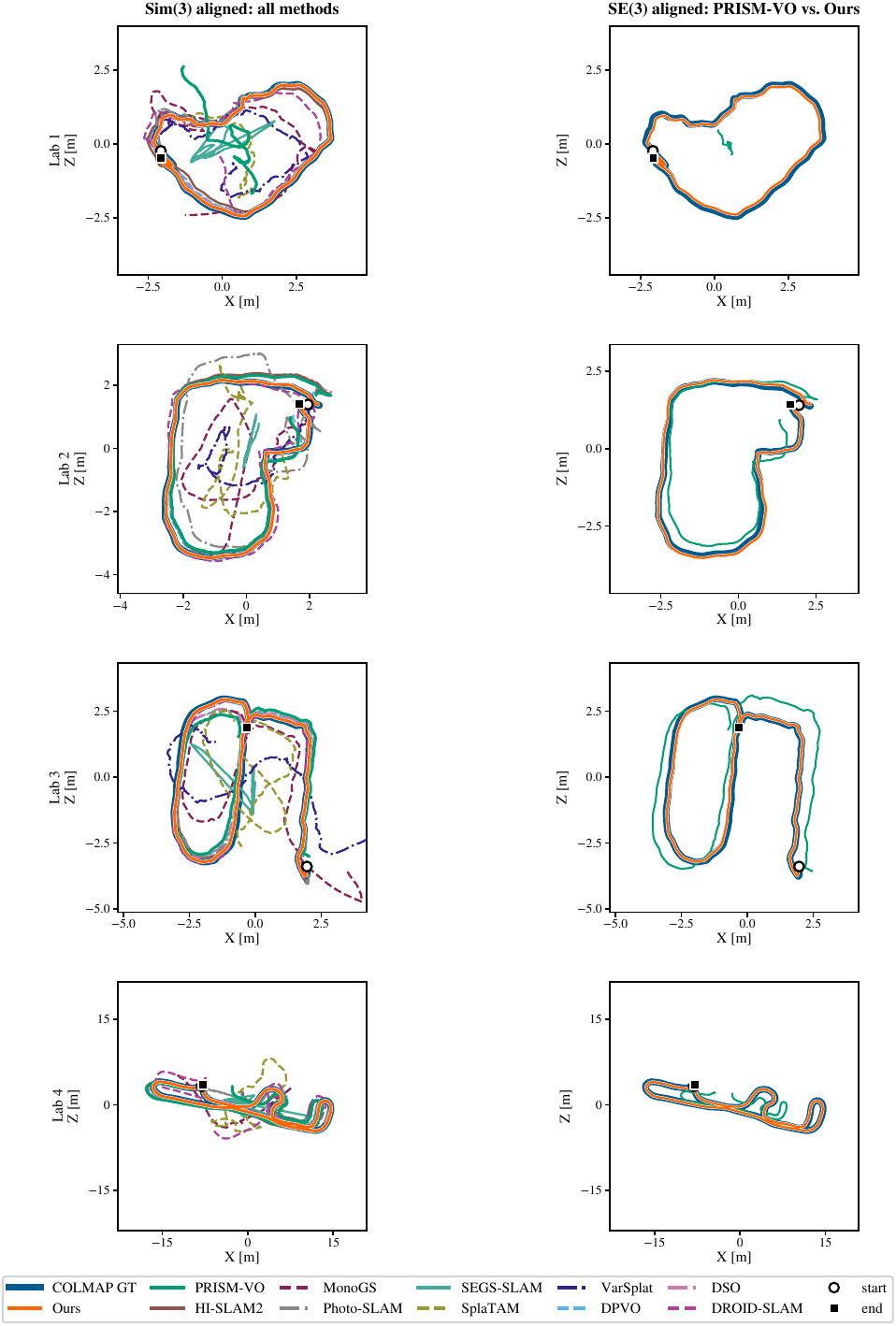}
  \caption{\textbf{Trajectories on LiFLab.} Each row shows one recording of \cref{tab:liflab_pose_bottom}, from top to bottom Lab1 to Lab4. Left: the methods in the legend after $\Sim{3}$ alignment to the COLMAP ground truth. Right: PRISM-VO and \method after $\SE{3}$ alignment. The circle and the square mark the start and the end.}
  \label{fig:suppl_traj_liflab}
\end{figure*}

\paragraph{Tracking results.}
\Cref{tab:liflab_pose_bottom} gives the $\Sim{3}$ T and R of every method and the $\SE{3}$ T of the two methods that claim metric scale.
\Cref{fig:suppl_traj_liflab} plots the trajectories, with $\Sim{3}$ alignment on the left and $\SE{3}$ alignment of PRISM-VO and \method on the right.
\method has the lowest T and R on every recording, with T 3 to 15 times below the next best method: 29 to 45\,mm on the three room loops and 133\,mm on the corridor.
The baselines split by orientation: HI-SLAM2 and DPVO keep it on all four recordings at 2.3 to 4.0$^\circ$ but reach 125 to 329\,mm on Lab1 to Lab3, and every other baseline loses it on at least one recording.
On the corridor, Lab4, every baseline exceeds 1.9\,m, including those that keep its heading within 4$^\circ$, while \method drifts 133\,mm over the 83\,m path.
The corridor is a long stretch of blank walls walked at 1\,m/s, the condition that breaks the trackers on the hard sequences of \cref{sec:hard}.
\method tracks through it with the safeguards of \cref{sec:robust}: motion extrapolation, the bounded pull of stored edges and step control.
The metric scale holds for \method: its $\SE{3}$ T exceeds its $\Sim{3}$ T by at most 13\,mm.
For PRISM-VO the excess grows with the path from 57\,mm to 2.3\,m, which we read as drift of its marginalised window as on LiFMCR (\cref{sec:results}).
Both take the scale from the same decoded depth, and \method keeps it by handling the depth error at three levels (\cref{sec:errmodel,sec:msa}). The radial correction removes the systematic error once, MSA corrects the scale error of each keyframe online, and the noise model weights each pixel.
On this harder dataset every method's error grows, but \method keeps the orientation and the metric scale on all four recordings.

\begin{figure*}[t]
  \vspace{-10pt}
  \centering
  \includegraphics[width=0.72\textwidth]{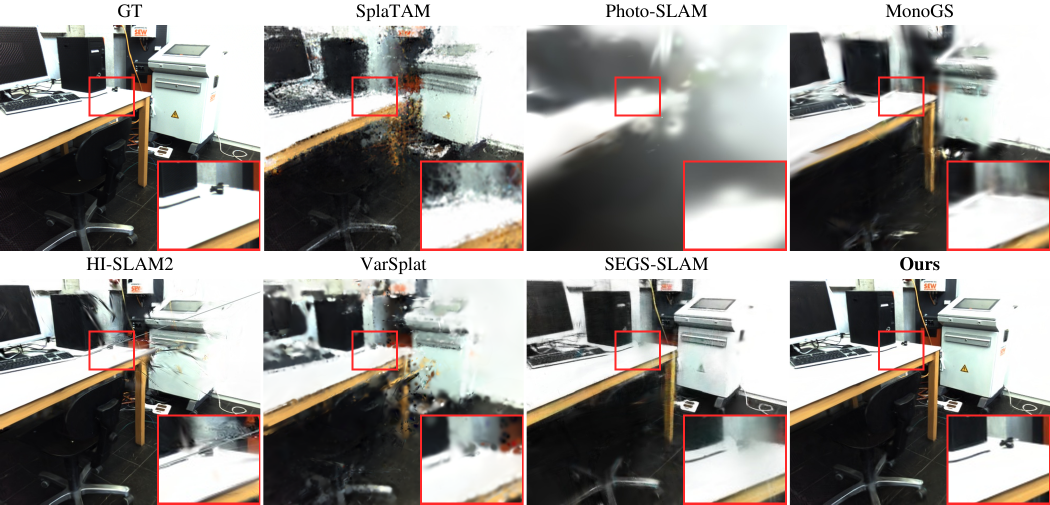}\\[8pt]
  \includegraphics[width=0.72\textwidth]{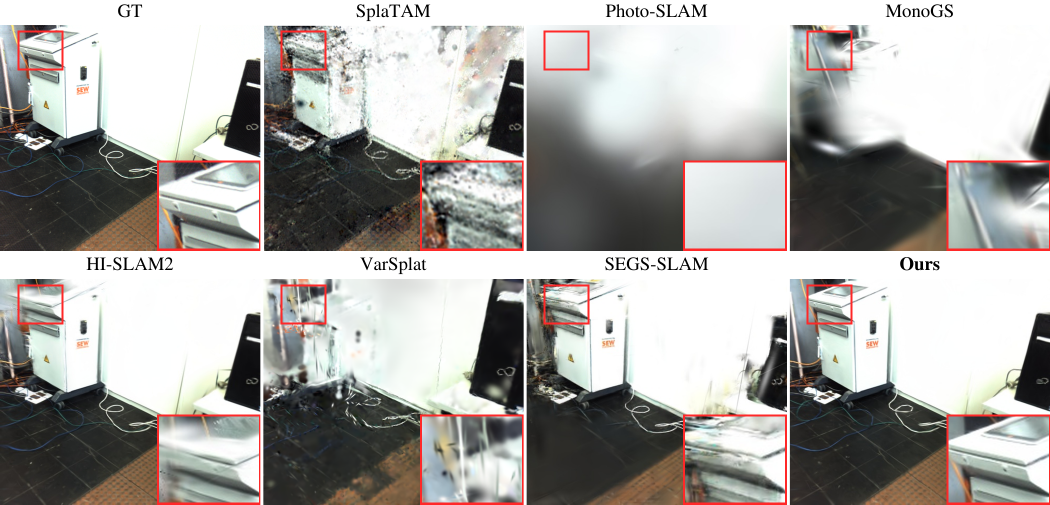}\\[8pt]
  \includegraphics[width=0.72\textwidth]{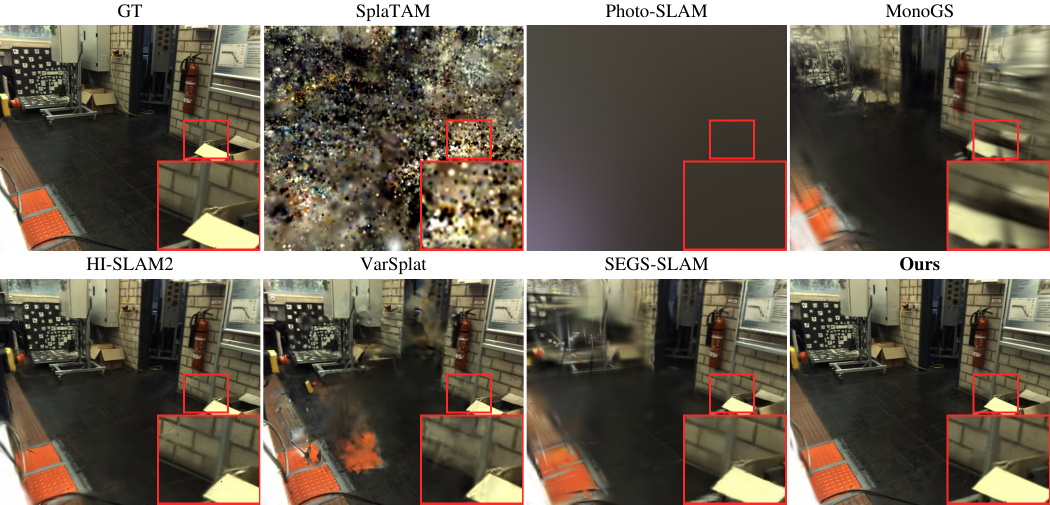}
  \caption{\textbf{Rendering examples on LiFLab.} Each block of two rows shows one frame of a recording of \cref{tab:liflab_render}, from top to bottom Lab1, Lab2 and Lab3. GT is the total-focus image, and the other panels are rendered from the map of each method. The inset enlarges the region in the red box.}
  \label{fig:suppl_liflab_render}
\end{figure*}

\paragraph{Map rendering results.}
\method has the best average PSNR, SSIM and LPIPS of 29.42\,dB, 0.903 and 0.126, and HI-SLAM2 follows with 28.49\,dB, 0.895 and 0.145 (\cref{tab:liflab_render}).
It is first in all three metrics on Lab1 to Lab3 and second behind HI-SLAM2 on Lab4.
Its PSNR lead of 1.0 to 1.5\,dB on Lab1 to Lab3 and its loss of 0.24\,dB on Lab4 are small against its lead of 4.7\,dB over HI-SLAM2 on LiFMCR (\cref{tab:lifmcr}).
Each method renders at the poses it estimates, so a map can reproduce the evaluated views even when its trajectory is wrong.
HI-SLAM2 therefore keeps 27.8 to 29.2\,dB although its $\Sim{3}$ T of 125\,mm to 2.5\,m is 3 to 19 times that of \method.
The other five methods render at 8.9 to 22.4\,dB, and all but Photo-SLAM have R of 22 to 169$^\circ$, so their maps are fitted to poses far from the true ones.
On the hard LiFMCR sequences these trackers lose the pose on short stretches of blank wall, where neither sparse points nor the gradient of a rendered map remain (\cref{sec:hard}).
LiFLab has blank walls and floors, so we read their lost poses as the same failure acting on longer parts of the recordings.
Photo-SLAM renders at 8.9 to 13.0\,dB even on Lab3, where its pose error of 138\,mm and 2.4$^\circ$ is close to that of HI-SLAM2, so its low PSNR has another cause that we do not attribute.
The lowest value of \method is 27.86\,dB on Lab4, where its trajectory error is also the largest at 133\,mm against 29 to 45\,mm.
On Lab1 to Lab3 we attribute the lead of \method to its map, which initialises every Gaussian from the metric BA depth at keyframe poses whose errors are the lowest of \cref{tab:liflab_pose_bottom} (\cref{sec:mapping}).
HI-SLAM2 drops less on Lab4, since its PSNR stays within 1.4\,dB over the four recordings against 2.6\,dB for \method.
We do not attribute this difference, since Lab4 is three to four times longer than the other recordings and the tables cannot separate what its length changes.
\Cref{fig:suppl_liflab_render} shows one frame of Lab1 to Lab3 rendered by every GS-SLAM method.

\paragraph{Dense depth results.}
\Cref{tab:liflab_depth_raw,tab:liflab_depth_median_scale} score the depth of every keyframe against the ToF depth, raw as estimated and median-scaled with each frame multiplied by the median ratio of ground truth to estimate.
The ToF points are projected into each depth map through the rig calibration without any estimated pose, so the score does not include the trajectory error in the evaluation pipeline.
With the depth as estimated, \method is first in every metric on every recording.
It has the lowest average error in every metric, with an AbsRel of 0.098 and 91.6\,\% of the pixels within the factor 1.25 of the ground truth.
DROID-SLAM is second with 0.206 and 73.2\,\%.
The median scale removes the scale error of each frame and leaves the shape of the depth.
HI-SLAM2 slightly outperforms \method in the median-scaled depth evaluation, with an average AbsRel of 0.076 against 0.088.
Its raw fraction within the factor 1.25 is 91.4\,\% on Lab1 but 24.1, 22.1 and 3.9\,\% on Lab2 to Lab4.
HI-SLAM2 sets its absolute scale by normalising the mean keyframe depth and fits the depth prior to its own depth with a free scale field~\cite{zhang2025hislam2}, so the absolute scale of the plenoptic depth is not carried into its map.
HI-SLAM2 thus keeps the relative depth of the prior, and \method keeps its absolute scale, with a raw AbsRel of 0.098 against 0.302 for HI-SLAM2. We read the opposite rankings of the median-scaled and the raw evaluation as a consequence of these different targets.
A depth that already has the metric scale changes little under the median scaling.
Without the median scaling, the AbsRel of \method rises only from 0.088 to 0.098 and that of DROID-SLAM from 0.191 to 0.206, against 0.076 to 0.302 for HI-SLAM2.
\method and DROID-SLAM keep the metric scale of the plenoptic depth better.
The remaining methods stay at an AbsRel of 0.28 to 0.38 after scaling. SEGS-SLAM, SplaTAM and VarSplat fail together with their trajectories (\cref{tab:liflab_pose_bottom}).

\begin{figure*}[p]
  \vspace{-10pt}
  \centering
  \includegraphics[height=0.9\textheight,keepaspectratio]{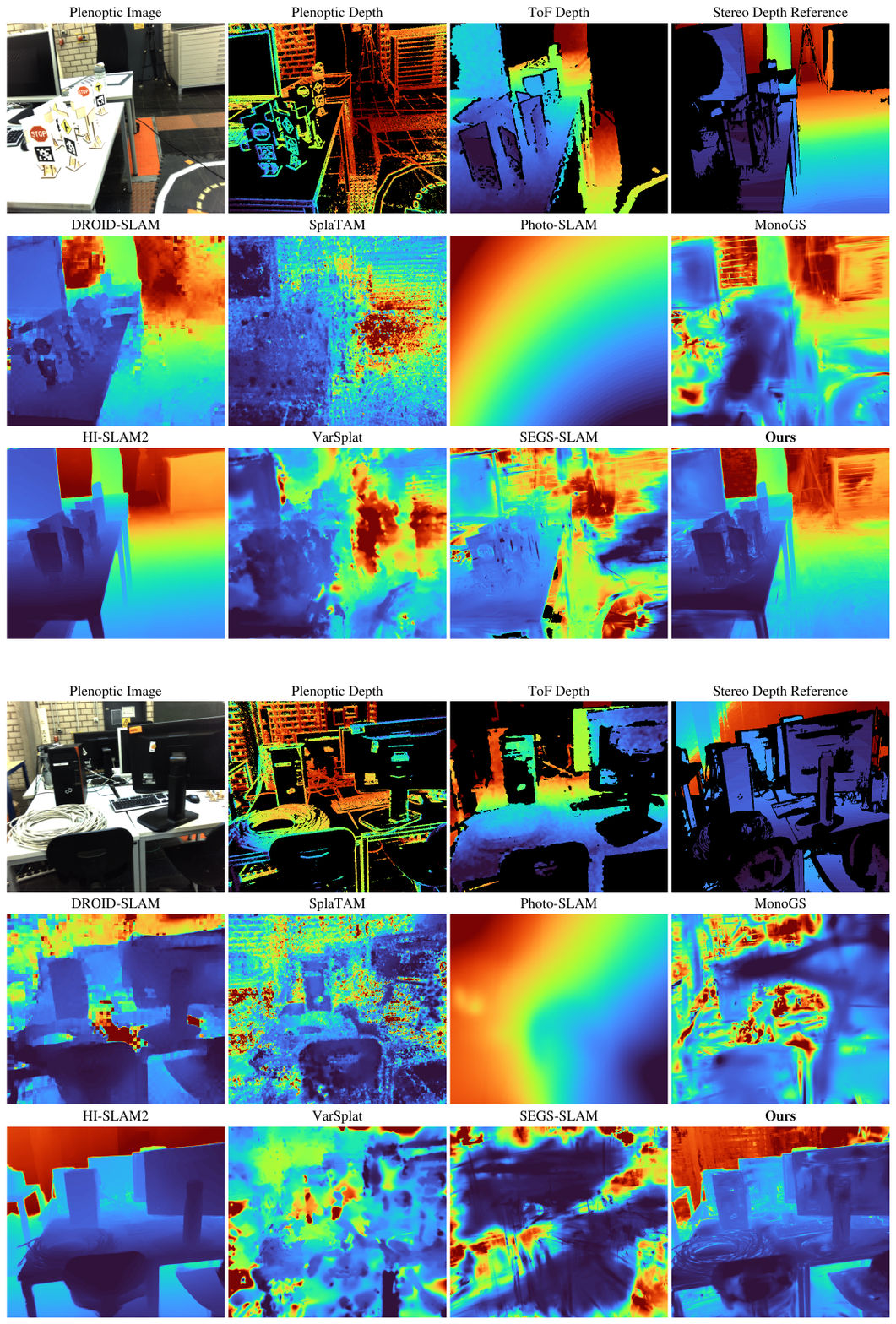}
  \vspace{-12pt}
  \caption{\textbf{Depth examples on LiFLab.} Each block of three rows shows one frame. The first row shows the total-focus image and the micro-image depth of the plenoptic camera, the ToF depth and a stereo depth. The other two rows show the depth of every method of \cref{tab:liflab_depth_raw}. Blue is near and red is far, and black marks pixels without depth.}
  \label{fig:suppl_liflab_depth}
  
\end{figure*}

\Cref{fig:suppl_liflab_depth} shows the depth of every method on two frames of LiFLab. The examples can clearly show that HI-SLAM2 and \method can estimate more consistent and accurate depth maps than the other methods. HI-SLAM2 focuses on the relative depth of one frame so its depth maps are smoother in the planes but loses fine details. In constrast, \method focuses on the metric scale without smoothing the input depth prior, so its depth map keeps the fine details, such as the cable on the desk of the second example.

\begin{table}[t]
\centering
\caption{Trajectory accuracy on 4 LiFLab recordings with $\Sim{3}$/$\SE{3}$ T (mm) and R ($^\circ$). 
VarSplat fails on Lab4, and its Avg is over Lab1 to Lab3. Best and second best are marked \protect\first{first} and \protect\second{second}, $\downarrow$: lower is better.}
\label{tab:liflab_pose_bottom}
\scriptsize
\setlength{\tabcolsep}{1.9pt}
\begin{tabular}{@{}ll l|cccc|c@{}}
\toprule
 &  &  & \multicolumn{4}{c|}{Per-recording} & \\
Method & Input & Metric & Lab1 & Lab2 & Lab3 & Lab4 & Avg \\
\midrule
\multirow{2}{*}{DSO} & \multirow{2}{*}{I} & $\Sim{3}$ T$\downarrow$ & 1198.24 & 343.73 & 205.44 & 2551.79 & 1074.80 \\
 &  & R$\downarrow$ & 56.76 & 3.94 & 2.67 & \second{3.25} & 16.66 \\
\cmidrule{1-8}
\multirow{2}{*}{ORB-SLAM3} & \multirow{2}{*}{I} & $\Sim{3}$ T$\downarrow$ & 1385.81 & 1586.59 & 325.31 & 2993.62 & 1572.83 \\
 &  & R$\downarrow$ & 58.91 & 49.71 & 11.94 & 9.06 & 32.40 \\
\cmidrule{1-8}
\multirow{2}{*}{DPVO} & \multirow{2}{*}{I} & $\Sim{3}$ T$\downarrow$ & \second{211.93} & \second{286.74} & 219.95 & 2527.03 & 811.41 \\
 &  & R$\downarrow$ & 4.03 & 3.43 & 2.60 & 3.67 & 3.43 \\
\cmidrule{1-8}
\multirow{2}{*}{MonoGS} & \multirow{2}{*}{I} & $\Sim{3}$ T$\downarrow$ & 1105.47 & 1947.71 & 1175.61 & 5128.00 & 2339.20 \\
 &  & R$\downarrow$ & 37.72 & 77.79 & 22.06 & 63.29 & 50.22 \\
\cmidrule{1-8}
\multirow{2}{*}{Photo-SLAM} & \multirow{2}{*}{I} & $\Sim{3}$ T$\downarrow$ & 718.57 & 681.50 & 137.62 & 2182.57 & 930.06 \\
 &  & R$\downarrow$ & 23.13 & 11.18 & 2.35 & 9.12 & 11.44 \\
\cmidrule{1-8}
\multirow{2}{*}{SEGS-SLAM} & \multirow{2}{*}{I} & $\Sim{3}$ T$\downarrow$ & 2022.12 & 2427.31 & 2124.57 & 8057.32 & 3657.83 \\
 &  & R$\downarrow$ & 169.16 & 102.22 & 84.39 & 103.23 & 114.75 \\
\midrule
\multirow{2}{*}{PRISM-VO} & \multirow{2}{*}{I+D} & $\Sim{3}$ T$\downarrow$ & 2238.60 & 318.67 & 310.17 & \second{1988.58} & 1214.01 \\
 &  & R$\downarrow$ & 135.74 & 4.27 & 8.11 & 4.01 & 38.03 \\
\cmidrule{1-8}
\multirow{2}{*}{DROID-SLAM} & \multirow{2}{*}{I+D} & $\Sim{3}$ T$\downarrow$ & 764.70 & 291.63 & 143.83 & 2829.46 & 1007.40 \\
 &  & R$\downarrow$ & 22.03 & 12.38 & 5.06 & 23.31 & 15.70 \\
\cmidrule{1-8}
\multirow{2}{*}{HI-SLAM2} & \multirow{2}{*}{I+D} & $\Sim{3}$ T$\downarrow$ & 224.44 & 329.26 & \second{124.90} & 2510.40 & \second{797.25} \\
 &  & R$\downarrow$ & \second{3.72} & \second{3.36} & \second{2.25} & 3.43 & \second{3.19} \\
\cmidrule{1-8}
\multirow{2}{*}{VarSplat} & \multirow{2}{*}{I+D} & $\Sim{3}$ T$\downarrow$ & 2226.20 & 2305.50 & 2420.70 & --- & 2317.47 \\
 &  & R$\downarrow$ & 142.36 & 123.98 & 105.71 & --- & 124.02 \\
\cmidrule{1-8}
\multirow{2}{*}{SplaTAM} & \multirow{2}{*}{I+D} & $\Sim{3}$ T$\downarrow$ & 1511.93 & 1719.28 & 1738.65 & 7230.26 & 3050.03 \\
 &  & R$\downarrow$ & 100.77 & 117.69 & 70.89 & 130.25 & 104.90 \\
\midrule
\multirow{2}{*}{\textbf{\method}} & \multirow{2}{*}{I+D} & $\Sim{3}$ T$\downarrow$ & \first{28.67} & \first{30.16} & \first{45.33} & \first{133.01} & \first{59.29} \\
 &  & R$\downarrow$ & \first{1.78} & \first{1.51} & \first{1.76} & \first{2.66} & \first{1.93} \\
\midrule\midrule
PRISM-VO & I+D & $\SE{3}$ T$\downarrow$ & 2323.68 & 375.39 & 584.05 & 4260.23 & 1885.84 \\
\cmidrule{1-8}
\textbf{\method} & I+D & $\SE{3}$ T$\downarrow$ & \first{32.74} & \first{31.16} & \first{45.34} & \first{146.10} & \first{63.84} \\
\bottomrule
\end{tabular}
\vspace{1.5em}
\end{table}

\begin{table}[t]
\centering
\caption{Rendering accuracy on 4 LiFLab recordings for the methods that build a map. PSNR (dB), SSIM and LPIPS of the rendered frames. VarSplat fails on Lab4, and its Avg is over Lab1 to Lab3. Best and second best are marked \protect\first{first} and \protect\second{second}, $\uparrow$: higher is better, $\downarrow$: lower is better.}
\label{tab:liflab_render}
\footnotesize
\setlength{\tabcolsep}{4.5pt}
\begin{tabular}{@{}ll|cccc|c@{}}
\toprule
 &  & \multicolumn{4}{c|}{Per-recording} & \\
Method & Metric & Lab1 & Lab2 & Lab3 & Lab4 & Avg \\
\midrule
MonoGS & PSNR$\uparrow$ & 18.07 & 17.83 & 18.38 & 15.61 & 17.47 \\
 & SSIM$\uparrow$ & 0.667 & 0.665 & 0.669 & 0.547 & 0.637 \\
 & LPIPS$\downarrow$ & 0.448 & 0.456 & 0.456 & 0.656 & 0.504 \\
\midrule
Photo-SLAM & PSNR$\uparrow$ & 8.90 & 11.59 & 10.08 & 13.02 & 10.90 \\
 & SSIM$\uparrow$ & 0.427 & 0.526 & 0.442 & 0.486 & 0.470 \\
 & LPIPS$\downarrow$ & 0.842 & 0.836 & 0.879 & 0.834 & 0.848 \\
\midrule
SEGS-SLAM & PSNR$\uparrow$ & 20.89 & 19.46 & 22.41 & 21.03 & 20.95 \\
 & SSIM$\uparrow$ & 0.715 & 0.681 & 0.769 & 0.705 & 0.718 \\
 & LPIPS$\downarrow$ & 0.397 & 0.428 & 0.360 & 0.416 & 0.400 \\
\midrule
HI-SLAM2 & PSNR$\uparrow$ & \second{28.94} & \second{29.16} & \second{27.75} & \first{28.10} & \second{28.49} \\
 & SSIM$\uparrow$ & \second{0.909} & \second{0.911} & \second{0.886} & \first{0.872} & \second{0.895} \\
 & LPIPS$\downarrow$ & \second{0.118} & \second{0.123} & \second{0.156} & \first{0.184} & \second{0.145} \\
\midrule
VarSplat & PSNR$\uparrow$ & 19.81 & 20.19 & 19.93 & --- & 19.98 \\
 & SSIM$\uparrow$ & 0.740 & 0.761 & 0.735 & --- & 0.745 \\
 & LPIPS$\downarrow$ & 0.716 & 0.695 & 0.672 & --- & 0.694 \\
\midrule
SplaTAM & PSNR$\uparrow$ & 14.12 & 12.39 & 13.94 & 12.85 & 13.32 \\
 & SSIM$\uparrow$ & 0.476 & 0.338 & 0.372 & 0.243 & 0.357 \\
 & LPIPS$\downarrow$ & 0.547 & 0.675 & 0.645 & 0.723 & 0.647 \\
\midrule
\textbf{\method} & PSNR$\uparrow$ & \first{30.43} & \first{30.19} & \first{29.21} & \second{27.86} & \first{29.42} \\
 & SSIM$\uparrow$ & \first{0.918} & \first{0.919} & \first{0.911} & \second{0.864} & \first{0.903} \\
 & LPIPS$\downarrow$ & \first{0.098} & \first{0.105} & \first{0.111} & \second{0.190} & \first{0.126} \\
\bottomrule
\end{tabular}
\end{table}

\begin{table}[t]
\centering
\caption{Ablation on all LiFMCR sequences of \cref{tab:lifmcr,tab:hard}. Each row of the upper block removes one component from \method. The lower block scores the keyframe poses after each stage. Bad: runs with $\Sim{3}$ T above 25\,mm.}
\label{tab:ablation}
\vspace{-8pt}
\footnotesize
\setlength{\tabcolsep}{2pt}
\begin{tabular*}{\columnwidth}{@{\extracolsep{\fill}} l cc cc @{}}
\toprule
Variant & $\SE{3}$ T$\downarrow$ & $\Sim{3}$ T$\downarrow$ & R$\downarrow$ & Bad$\downarrow$ \\
\midrule
\method & \makebox[2.3em][r]{7.72} & \makebox[2.3em][r]{2.80} & \makebox[1.8em][r]{0.80} & \makebox[2.3em][r]{0/78} \\
\midrule
\multicolumn{5}{l}{\textbf{Metric scale alignment}} \\
\hspace{0.5em}w/o MSA & \makebox[2.3em][r]{11.33} & \makebox[2.3em][r]{5.16} & \makebox[1.8em][r]{0.86} & \makebox[2.3em][r]{4/78} \\
\hspace{0.5em}w/o zero-mean constraint & \makebox[2.3em][r]{11.50} & \makebox[2.3em][r]{3.87} & \makebox[1.8em][r]{0.83} & \makebox[2.3em][r]{2/78} \\
\hspace{0.5em}w/o far term in $c_k$ & \makebox[2.3em][r]{10.94} & \makebox[2.3em][r]{4.24} & \makebox[1.8em][r]{0.83} & \makebox[2.3em][r]{0/78} \\
\multicolumn{5}{l}{\textbf{Error model of the plenoptic depth prior}} \\
\hspace{0.5em}w/o radial correction & \makebox[2.3em][r]{39.09} & \makebox[2.3em][r]{9.21} & \makebox[1.8em][r]{1.25} & \makebox[2.3em][r]{2/78} \\
\hspace{0.5em}w/o noise model         & \makebox[2.3em][r]{9.35} & \makebox[2.3em][r]{4.45} & \makebox[1.8em][r]{0.85} & \makebox[2.3em][r]{1/78} \\
\multicolumn{5}{l}{\textbf{Robust tracking}} \\
\hspace{0.5em}w/o motion extrapolation & \makebox[2.3em][r]{9.13} & \makebox[2.3em][r]{4.02} & \makebox[1.8em][r]{0.91} & \makebox[2.3em][r]{2/78} \\
\hspace{0.5em}w/o step control & \makebox[2.3em][r]{17.75} & \makebox[2.3em][r]{12.01} & \makebox[1.8em][r]{1.63} & \makebox[2.3em][r]{16/78} \\
\hspace{0.5em}w/o robust kernel & \makebox[2.3em][r]{67.06} & \makebox[2.3em][r]{42.22} & \makebox[1.8em][r]{4.76} & \makebox[2.3em][r]{23/78} \\
\midrule
\multicolumn{5}{l}{\textbf{Stages of \method, keyframe poses}} \\
\hspace{0.5em}tracker only & \makebox[2.3em][r]{14.49} & \makebox[2.3em][r]{11.23} & \makebox[1.8em][r]{1.02} & \makebox[2.3em][r]{11/78} \\
\hspace{0.5em}+ global BA & \makebox[2.3em][r]{7.88} & \makebox[2.3em][r]{3.12} & \makebox[1.8em][r]{0.81} & \makebox[2.3em][r]{0/78} \\
\hspace{0.5em}+ joint refinement & \makebox[2.3em][r]{7.62} & \makebox[2.3em][r]{2.86} & \makebox[1.8em][r]{0.79} & \makebox[2.3em][r]{0/78} \\
\bottomrule
\end{tabular*}
\vspace{-14pt}
\end{table}

\begin{table}[t]
\centering
\caption{Depth accuracy on 4 LiFLab recordings with the depth as estimated, without scaling. VarSplat fails on Lab4, and its Avg is over Lab1 to Lab3. Best and second best are marked \protect\first{first} and \protect\second{second}, $\uparrow$: higher is better, $\downarrow$: lower is better.}
\label{tab:liflab_depth_raw}
\footnotesize
\setlength{\tabcolsep}{2.1pt}
\begin{tabular}{@{}ll|ccc|ccc@{}}
\toprule
\multirow{2}{*}{Method} & \multirow{2}{*}{Input} & \multirow{2}{*}{AbsRel$\downarrow$} & \multirow{2}{*}{RMSE$\downarrow$} & \multirow{2}{*}{MAE$\downarrow$} & \multicolumn{3}{c}{$\delta\!<$ $\uparrow$} \\
\cmidrule{6-8}
 &  &  &  &  & $1.25$ & $1.25^{2}$ & $1.25^{3}$ \\
\midrule
\multicolumn{8}{@{}l}{\textit{Lab1}} \\
MonoGS & I & 0.596 & 1.225 & 1.115 & 0.068 & 0.159 & 0.265 \\
Photo-SLAM & I & 0.616 & 1.219 & 1.115 & 0.123 & 0.251 & 0.366 \\
SEGS-SLAM & I & 0.555 & 1.121 & 1.006 & 0.118 & 0.261 & 0.408 \\
DROID-SLAM & I+D & 0.236 & 0.629 & 0.407 & 0.722 & 0.895 & 0.949 \\
SplaTAM & I+D & 0.362 & 0.863 & 0.666 & 0.366 & 0.645 & 0.828 \\
VarSplat & I+D & 0.349 & 0.903 & 0.653 & 0.440 & 0.741 & 0.901 \\
HI-SLAM2 & I+D & \second{0.124} & \second{0.367} & \second{0.224} & \second{0.914} & \second{0.960} & \second{0.980} \\
\textbf{\method} & I+D & \first{0.100} & \first{0.331} & \first{0.176} & \first{0.933} & \first{0.970} & \first{0.982} \\
\midrule
\multicolumn{8}{@{}l}{\textit{Lab2}} \\
MonoGS & I & 0.557 & 1.194 & 1.077 & 0.089 & 0.225 & 0.367 \\
Photo-SLAM & I & 0.801 & 1.499 & 1.408 & 0.007 & 0.016 & 0.032 \\
SEGS-SLAM & I & 0.577 & 1.264 & 1.137 & 0.129 & 0.255 & 0.367 \\
DROID-SLAM & I+D & \second{0.243} & \second{0.614} & \second{0.400} & \second{0.691} & \second{0.861} & 0.929 \\
SplaTAM & I+D & 0.411 & 0.939 & 0.726 & 0.344 & 0.609 & 0.777 \\
VarSplat & I+D & 0.365 & 0.889 & 0.637 & 0.444 & 0.741 & 0.893 \\
HI-SLAM2 & I+D & 0.310 & 0.618 & 0.539 & 0.241 & 0.724 & \second{0.945} \\
\textbf{\method} & I+D & \first{0.111} & \first{0.323} & \first{0.187} & \first{0.884} & \first{0.959} & \first{0.984} \\
\midrule
\multicolumn{8}{@{}l}{\textit{Lab3}} \\
MonoGS & I & 0.569 & 1.215 & 1.038 & 0.109 & 0.218 & 0.319 \\
Photo-SLAM & I & 0.790 & 1.525 & 1.371 & 0.014 & 0.024 & 0.033 \\
SEGS-SLAM & I & 0.652 & 1.376 & 1.198 & 0.157 & 0.288 & 0.410 \\
DROID-SLAM & I+D & \second{0.190} & \second{0.382} & \second{0.257} & \second{0.738} & \second{0.929} & 0.973 \\
SplaTAM & I+D & 0.483 & 0.946 & 0.693 & 0.377 & 0.667 & 0.834 \\
VarSplat & I+D & 0.398 & 0.862 & 0.591 & 0.452 & 0.753 & 0.893 \\
HI-SLAM2 & I+D & 0.368 & 0.600 & 0.533 & 0.221 & 0.898 & \second{0.980} \\
\textbf{\method} & I+D & \first{0.108} & \first{0.242} & \first{0.159} & \first{0.882} & \first{0.971} & \first{0.988} \\
\midrule
\multicolumn{8}{@{}l}{\textit{Lab4}} \\
MonoGS & I & 0.743 & 2.199 & 2.051 & 0.024 & 0.058 & 0.114 \\
Photo-SLAM & I & 0.819 & 2.234 & 2.061 & 0.065 & 0.131 & 0.193 \\
SEGS-SLAM & I & 0.737 & 2.543 & 2.412 & 0.044 & 0.094 & 0.153 \\
DROID-SLAM & I+D & \second{0.154} & \second{0.498} & \second{0.378} & \second{0.778} & \second{0.958} & \second{0.989} \\
SplaTAM & I+D & 0.461 & 1.398 & 1.106 & 0.326 & 0.595 & 0.785 \\
VarSplat & I+D & --- & --- & --- & --- & --- & --- \\
HI-SLAM2 & I+D & 0.406 & 1.131 & 1.070 & 0.039 & 0.534 & 0.680 \\
\textbf{\method} & I+D & \first{0.072} & \first{0.257} & \first{0.175} & \first{0.966} & \first{0.992} & \first{0.997} \\
\midrule
\multicolumn{8}{@{}l}{\textit{Avg}} \\
MonoGS & I & 0.616 & 1.458 & 1.320 & 0.073 & 0.165 & 0.266 \\
Photo-SLAM & I & 0.757 & 1.619 & 1.489 & 0.052 & 0.106 & 0.156 \\
SEGS-SLAM & I & 0.630 & 1.576 & 1.438 & 0.112 & 0.225 & 0.335 \\
DROID-SLAM & I+D & \second{0.206} & \second{0.531} & \second{0.361} & \second{0.732} & \second{0.911} & \second{0.960} \\
SplaTAM & I+D & 0.429 & 1.037 & 0.798 & 0.353 & 0.629 & 0.806 \\
VarSplat & I+D & 0.371 & 0.885 & 0.627 & 0.445 & 0.745 & 0.896 \\
HI-SLAM2 & I+D & 0.302 & 0.679 & 0.592 & 0.354 & 0.779 & 0.896 \\
\textbf{\method} & I+D & \first{0.098} & \first{0.288} & \first{0.174} & \first{0.916} & \first{0.973} & \first{0.988} \\
\bottomrule
\end{tabular}
\end{table}

\begin{table}[t]
\centering
\caption{Depth accuracy on 4 LiFLab recordings after scaling the depth of each frame by the median ratio of ground truth to estimate. VarSplat fails on Lab4, and its Avg is over Lab1 to Lab3. Best and second best are marked \protect\first{first} and \protect\second{second}, $\uparrow$: higher is better, $\downarrow$: lower is better.}
\label{tab:liflab_depth_median_scale}
\footnotesize
\setlength{\tabcolsep}{2.1pt}
\begin{tabular}{@{}ll|ccc|ccc@{}}
\toprule
\multirow{2}{*}{Method} & \multirow{2}{*}{Input} & \multirow{2}{*}{AbsRel$\downarrow$} & \multirow{2}{*}{RMSE$\downarrow$} & \multirow{2}{*}{MAE$\downarrow$} & \multicolumn{3}{c}{$\delta\!<$ $\uparrow$} \\
\cmidrule{6-8}
 &  &  &  &  & $1.25$ & $1.25^{2}$ & $1.25^{3}$ \\
\midrule
\multicolumn{8}{@{}l}{\textit{Lab1}} \\
MonoGS & I & 0.354 & 0.800 & 0.597 & 0.482 & 0.739 & 0.879 \\
Photo-SLAM & I & 0.301 & 0.684 & 0.517 & 0.544 & 0.785 & 0.892 \\
SEGS-SLAM & I & 0.353 & 0.805 & 0.602 & 0.441 & 0.714 & 0.863 \\
DROID-SLAM & I+D & 0.234 & 0.614 & 0.414 & 0.708 & 0.848 & 0.896 \\
SplaTAM & I+D & 0.348 & 0.863 & 0.635 & 0.417 & 0.718 & 0.888 \\
VarSplat & I+D & 0.335 & 0.870 & 0.625 & 0.461 & 0.754 & 0.894 \\
HI-SLAM2 & I+D & \first{0.091} & \second{0.327} & \first{0.164} & \first{0.915} & \second{0.967} & \second{0.986} \\
\textbf{\method} & I+D & \second{0.099} & \first{0.297} & \second{0.175} & \second{0.911} & \first{0.977} & \first{0.990} \\
\midrule
\multicolumn{8}{@{}l}{\textit{Lab2}} \\
MonoGS & I & 0.320 & 0.699 & 0.522 & 0.495 & 0.774 & 0.911 \\
Photo-SLAM & I & 0.259 & 0.535 & 0.392 & 0.602 & 0.836 & 0.931 \\
SEGS-SLAM & I & 0.419 & 0.936 & 0.699 & 0.406 & 0.666 & 0.818 \\
DROID-SLAM & I+D & 0.256 & 0.627 & 0.434 & 0.669 & 0.813 & 0.876 \\
SplaTAM & I+D & 0.381 & 0.893 & 0.661 & 0.403 & 0.685 & 0.847 \\
VarSplat & I+D & 0.344 & 0.856 & 0.606 & 0.473 & 0.751 & 0.895 \\
HI-SLAM2 & I+D & \first{0.102} & \second{0.332} & \first{0.167} & \first{0.902} & \second{0.956} & \second{0.981} \\
\textbf{\method} & I+D & \second{0.106} & \first{0.317} & \second{0.178} & \second{0.888} & \first{0.961} & \first{0.984} \\
\midrule
\multicolumn{8}{@{}l}{\textit{Lab3}} \\
MonoGS & I & 0.327 & 0.664 & 0.475 & 0.517 & 0.793 & 0.914 \\
Photo-SLAM & I & 0.277 & 0.649 & 0.449 & 0.568 & 0.813 & 0.909 \\
SEGS-SLAM & I & 0.385 & 0.976 & 0.707 & 0.427 & 0.692 & 0.842 \\
DROID-SLAM & I+D & 0.163 & 0.361 & 0.227 & 0.802 & 0.944 & 0.978 \\
SplaTAM & I+D & 0.395 & 0.847 & 0.606 & 0.417 & 0.705 & 0.869 \\
VarSplat & I+D & 0.359 & 0.815 & 0.552 & 0.473 & 0.759 & 0.897 \\
HI-SLAM2 & I+D & \first{0.067} & \first{0.172} & \first{0.099} & \first{0.950} & \first{0.991} & \first{0.997} \\
\textbf{\method} & I+D & \second{0.092} & \second{0.223} & \second{0.131} & \second{0.919} & \second{0.977} & \second{0.990} \\
\midrule
\multicolumn{8}{@{}l}{\textit{Lab4}} \\
MonoGS & I & 0.294 & 0.904 & 0.671 & 0.566 & 0.807 & 0.919 \\
Photo-SLAM & I & 0.283 & 0.901 & 0.669 & 0.574 & 0.799 & 0.904 \\
SEGS-SLAM & I & 0.305 & 1.131 & 0.895 & 0.487 & 0.748 & 0.883 \\
DROID-SLAM & I+D & 0.110 & 0.397 & 0.251 & 0.873 & 0.969 & 0.991 \\
SplaTAM & I+D & 0.398 & 1.282 & 0.998 & 0.350 & 0.630 & 0.813 \\
VarSplat & I+D & --- & --- & --- & --- & --- & --- \\
HI-SLAM2 & I+D & \first{0.044} & \first{0.200} & \first{0.107} & \first{0.977} & \first{0.993} & \first{0.997} \\
\textbf{\method} & I+D & \second{0.054} & \second{0.224} & \second{0.130} & \second{0.972} & \first{0.993} & \first{0.997} \\
\midrule
\multicolumn{8}{@{}l}{\textit{Avg}} \\
MonoGS & I & 0.324 & 0.767 & 0.566 & 0.515 & 0.778 & 0.906 \\
Photo-SLAM & I & 0.280 & 0.692 & 0.507 & 0.572 & 0.808 & 0.909 \\
SEGS-SLAM & I & 0.366 & 0.962 & 0.726 & 0.440 & 0.705 & 0.852 \\
DROID-SLAM & I+D & 0.191 & 0.500 & 0.332 & 0.763 & 0.894 & 0.935 \\
SplaTAM & I+D & 0.381 & 0.971 & 0.725 & 0.397 & 0.685 & 0.854 \\
VarSplat & I+D & 0.346 & 0.847 & 0.594 & 0.469 & 0.755 & 0.895 \\
HI-SLAM2 & I+D & \first{0.076} & \first{0.258} & \first{0.134} & \first{0.936} & \first{0.977} & \first{0.990} \\
\textbf{\method} & I+D & \second{0.088} & \second{0.265} & \second{0.154} & \second{0.923} & \first{0.977} & \first{0.990} \\
\bottomrule
\end{tabular}
\end{table}

\subsection{Ablation Study}
\label{sec:ablation}

\Cref{tab:ablation} upper block switches off one component of \method per row, and we compare the rows by $\SE{3}$ T, the error that includes the metric scale. The results in the table validate our system design.
Bad runs are counted after $\Sim{3}$ alignment and thus mark errors in the shape of the trajectory.
Without MSA (\cref{sec:msa}) $\SE{3}$ T rises to 11.33\,mm, and without the far term of its bound $c_k$ to 10.94\,mm.
Without the zero-mean constraint it rises to a similar 11.50\,mm, as this constraint ties the absolute scale to the mean scale of the prior.
This mean is metric only once the radial correction of \cref{eq:vdist} has removed the systematic bias of the prior.
Without the correction $\SE{3}$ T rises to 39.09\,mm with only 2 bad runs, so most of this error lies in the absolute scale.
Without the noise model of \cref{eq:sigma} it rises to 9.35\,mm.
The safeguards of \cref{sec:robust} keep the shape of the trajectory: without step control and without the robust kernel $\SE{3}$ T rises to 17.75 and 67.06\,mm with 16 and 23 bad runs against none for \method.
Without motion extrapolation it rises to 9.13\,mm with 2 bad runs.

In the lower block the global BA lowers $\SE{3}$ T of the keyframe poses after the tracker to 7.88\,mm and the bad runs to none, as it connects keyframes across the whole sequence.
The joint refinement lowers it further to 7.62\,mm.

\section{Conclusion}
\label{sec:conclusion}

We presented \method, the first online metric Gaussian splatting SLAM for a single focused plenoptic camera.
The decoded plenoptic depth enters the local and the global dense bundle adjustment as metric anchors, so the trajectory and the 3D Gaussian map are metric from one passive sensor.
A radial correction calibrated once per camera removes its systematic bias, metric scale alignment removes the scale error of each keyframe while keeping the absolute scale of the prior, and a noise model weights each anchor by its per-pixel noise.
Treated this way, the depth supplies the metric scale and its errors stay out of the shape of the reconstruction.
Motion extrapolation, a robust kernel on the stored correspondences and step control keep tracking stable on fast and low-texture stretches where image and depth fail together.
On LiFMCR, \method lowers the metric trajectory error from 84.86\,mm for the plenoptic odometry PRISM-VO to 7.06\,mm and renders with the highest PSNR of the Gaussian splatting systems.
The hard LiFMCR sequences and SSPVO dataset cross validate the performance of robust metric tracking of our method.
On LiFLab, our new dataset with pose and depth ground truth, \method has the lowest trajectory error on every recording and the lowest depth error without scaling.

\clearpage
{
    \small
    \bibliographystyle{ieeenat_fullname}
    \bibliography{main}

\begin{thebibliography}{43}
\providecommand{\natexlab}[1]{#1}
\providecommand{\url}[1]{\texttt{#1}}
\expandafter\ifx\csname urlstyle\endcsname\relax
  \providecommand{\doi}[1]{doi: #1}\else
  \providecommand{\doi}{doi: \begingroup \urlstyle{rm}\Url}\fi

\bibitem[Campos et~al.(2021)Campos, Elvira, Rodr{\'i}guez, Montiel, and
  Tard{\'o}s]{campos2021orbslam3}
Carlos Campos, Richard Elvira, Juan J.~G{\'o}mez Rodr{\'i}guez, Jos{\'e} M.~M.
  Montiel, and Juan~D. Tard{\'o}s.
\newblock {ORB-SLAM3}: An accurate open-source library for visual,
  visual-inertial, and multimap {SLAM}.
\newblock \emph{IEEE Trans. Robot.}, 37\penalty0 (6):\penalty0 1874--1890,
  2021.

\bibitem[Davison et~al.(2007)Davison, Reid, Molton, and
  Stasse]{davison2007monoslam}
Andrew~J. Davison, Ian~D. Reid, Nicholas~D. Molton, and Olivier Stasse.
\newblock {MonoSLAM}: Real-time single camera {SLAM}.
\newblock \emph{IEEE Transactions on Pattern Analysis and Machine
  Intelligence}, 29\penalty0 (6):\penalty0 1052--1067, 2007.

\bibitem[Engel et~al.(2014)Engel, Sch{\"o}ps, and Cremers]{engel2014lsdslam}
Jakob Engel, Thomas Sch{\"o}ps, and Daniel Cremers.
\newblock {LSD-SLAM}: Large-scale direct monocular {SLAM}.
\newblock In \emph{European Conference on Computer Vision (ECCV)}, pages
  834--849, 2014.

\bibitem[Engel et~al.(2018)Engel, Koltun, and Cremers]{engel2018dso}
Jakob Engel, Vladlen Koltun, and Daniel Cremers.
\newblock Direct sparse odometry.
\newblock \emph{IEEE TPAMI}, 40\penalty0 (3):\penalty0 611--625, 2018.

\bibitem[Fleith et~al.(2025)Fleith, Ahmed, Cremers, and
  Zeller]{fleith2024lifcal}
Aymeric Fleith, Doaa Ahmed, Daniel Cremers, and Niclas Zeller.
\newblock {LiFCal}: Online light field camera calibration via bundle
  adjustment.
\newblock In \emph{Pattern Recognition (DAGM GCPR 2024)}, pages 120--136.
  Springer, 2025.

\bibitem[Fleith et~al.(2026{\natexlab{a}})Fleith, Zirbel, Cremers, and
  Zeller]{fleith2026lifmcr}
Aymeric Fleith, Julian Zirbel, Daniel Cremers, and Niclas Zeller.
\newblock {LiFMCR}: Dataset and benchmark for light field multi-camera
  registration.
\newblock In \emph{Advances in Visual Computing (ISVC 2025)}, pages 449--463.
  Springer, 2026{\natexlab{a}}.

\bibitem[Fleith et~al.(2026{\natexlab{b}})Fleith, Zirbel, Cremers, and
  Zeller]{fleith2026prismvo}
Aymeric Fleith, Julian Zirbel, Daniel Cremers, and Niclas Zeller.
\newblock {PRISM-VO}: Scale-aware visual odometry using photometric plenoptic
  bundle adjustment.
\newblock In \emph{ECCV}, pages 408--426. Springer, 2026{\natexlab{b}}.

\bibitem[Foix et~al.(2011)Foix, Aleny{\`a}, and Torras]{foix2011tof}
Sergi Foix, Guillem Aleny{\`a}, and Carme Torras.
\newblock Lock-in time-of-flight ({ToF}) cameras: A survey.
\newblock \emph{IEEE Sensors J.}, 11\penalty0 (9):\penalty0 1917--1926, 2011.

\bibitem[Hazirbas et~al.(2018)Hazirbas, Soyer, Staab, Leal-Taix{\'e}, and
  Cremers]{hazirbas2018ddff}
Caner Hazirbas, Sebastian~Georg Soyer, Maximilian~Christian Staab, Laura
  Leal-Taix{\'e}, and Daniel Cremers.
\newblock Deep depth from focus.
\newblock In \emph{ACCV}, 2018.

\bibitem[Hecht(2002)]{hecht2002optics}
Eugene Hecht.
\newblock \emph{Optics}.
\newblock Addison Wesley, 4 edition, 2002.

\bibitem[Huang et~al.(2024)Huang, Li, Cheng, and Yeung]{huang2024photoslam}
Huajian Huang, Longwei Li, Hui Cheng, and Sai-Kit Yeung.
\newblock {Photo-SLAM}: Real-time simultaneous localization and photorealistic
  mapping for monocular, stereo, and {RGB-D} cameras.
\newblock In \emph{CVPR}, 2024.

\bibitem[Huber(1964)]{huber1964robust}
Peter~J. Huber.
\newblock Robust estimation of a location parameter.
\newblock \emph{The Annals of Mathematical Statistics}, 35\penalty0
  (1):\penalty0 73--101, 1964.

\bibitem[Javidi and Martini(2024)]{javidi2024kulfr8}
Kamran Javidi and Maria~G. Martini.
\newblock A light-field video dataset of scenes with moving objects captured
  with a plenoptic video camera.
\newblock \emph{Electronics}, 13\penalty0 (11):\penalty0 2223, 2024.

\bibitem[Jing et~al.(2025)Jing, Luo, Mao, and
  Mikolajczyk]{jing2025stereoanyvideo}
Junpeng Jing, Weixun Luo, Ye Mao, and Krystian Mikolajczyk.
\newblock Stereo any video: Temporally consistent stereo matching.
\newblock In \emph{ICCV}, 2025.

\bibitem[Keetha et~al.(2024)Keetha, Karhade, Jatavallabhula, Yang, Scherer,
  Ramanan, and Luiten]{keetha2024splatam}
Nikhil Keetha, Jay Karhade, Krishna~Murthy Jatavallabhula, Gengshan Yang,
  Sebastian Scherer, Deva Ramanan, and Jonathon Luiten.
\newblock {SplaTAM}: Splat, track \& map {3D} {Gaussians} for dense {RGB-D}
  {SLAM}.
\newblock In \emph{CVPR}, 2024.

\bibitem[Kerbl et~al.(2023)Kerbl, Kopanas, Leimk{\"u}hler, and
  Drettakis]{kerbl2023gaussians}
Bernhard Kerbl, Georgios Kopanas, Thomas Leimk{\"u}hler, and George Drettakis.
\newblock {3D} {Gaussian} splatting for real-time radiance field rendering.
\newblock \emph{ACM TOG}, 42\penalty0 (4), 2023.

\bibitem[Labussi{\`e}re et~al.(2023)Labussi{\`e}re, Teuli{\`e}re, and
  Ait-Aider]{labussiere2023blur}
Mathieu Labussi{\`e}re, C{\'e}line Teuli{\`e}re, and Omar Ait-Aider.
\newblock Blur aware metric depth estimation with multi-focus plenoptic
  cameras.
\newblock \emph{Comput. Vis. Image Underst.}, 235:\penalty0 103802, 2023.

\bibitem[Lasheras-Hernandez et~al.(2025)Lasheras-Hernandez, Strobl, Izquierdo,
  Bodenm{\"u}ller, Triebel, and Civera]{lasheras2025single}
Blanca Lasheras-Hernandez, Klaus~H. Strobl, Sergio Izquierdo, Tim
  Bodenm{\"u}ller, Rudolph Triebel, and Javier Civera.
\newblock Single-shot metric depth from focused plenoptic cameras.
\newblock In \emph{IEEE Int. Conf. Robot. Autom. (ICRA)}, 2025.

\bibitem[Matsuki et~al.(2024)Matsuki, Murai, Kelly, and
  Davison]{matsuki2024gaussian}
Hidenobu Matsuki, Riku Murai, Paul H.~J. Kelly, and Andrew~J. Davison.
\newblock {Gaussian} splatting {SLAM}.
\newblock In \emph{CVPR}, 2024.

\bibitem[Mur-Artal and Tard{\'o}s(2017)]{murartal2017orbslam2}
Ra{\'u}l Mur-Artal and Juan~D. Tard{\'o}s.
\newblock {ORB-SLAM2}: An open-source {SLAM} system for monocular, stereo, and
  {RGB-D} cameras.
\newblock \emph{IEEE Transactions on Robotics}, 33\penalty0 (5):\penalty0
  1255--1262, 2017.

\bibitem[Mur-Artal et~al.(2015)Mur-Artal, Montiel, and
  Tard{\'o}s]{murartal2015orbslam}
Ra{\'u}l Mur-Artal, Jos{\'e} M.~M. Montiel, and Juan~D. Tard{\'o}s.
\newblock {ORB-SLAM}: A versatile and accurate monocular {SLAM} system.
\newblock \emph{IEEE Trans. Robot.}, 31\penalty0 (5):\penalty0 1147--1163,
  2015.

\bibitem[Newcombe et~al.(2011)Newcombe, Izadi, Hilliges, Molyneaux, Kim,
  Davison, Kohli, Shotton, Hodges, and Fitzgibbon]{newcombe2011kinectfusion}
Richard~A. Newcombe, Shahram Izadi, Otmar Hilliges, David Molyneaux, David Kim,
  Andrew~J. Davison, Pushmeet Kohli, Jamie Shotton, Steve Hodges, and Andrew
  Fitzgibbon.
\newblock {KinectFusion}: Real-time dense surface mapping and tracking.
\newblock In \emph{IEEE International Symposium on Mixed and Augmented Reality
  (ISMAR)}, pages 127--136, 2011.

\bibitem[Nocedal and Wright(2006)]{nocedal2006numerical}
Jorge Nocedal and Stephen~J. Wright.
\newblock \emph{Numerical Optimization}.
\newblock Springer, 2 edition, 2006.

\bibitem[Pertuz et~al.(2018)Pertuz, Pulido-Herrera, and
  Kamarainen]{pertuz2018focus}
Said Pertuz, Edith Pulido-Herrera, and Joni-Kristian Kamarainen.
\newblock Focus model for metric depth estimation in standard plenoptic
  cameras.
\newblock \emph{ISPRS J. Photogramm. Remote Sens.}, 144:\penalty0 38--47, 2018.

\bibitem[Perwa{\ss} and Wietzke(2012)]{perwass2012single}
Christian Perwa{\ss} and Lennart Wietzke.
\newblock Single lens {3D}-camera with extended depth-of-field.
\newblock In \emph{Human Vision and Electronic Imaging XVII}, page 829108,
  2012.

\bibitem[Qin et~al.(2018)Qin, Li, and Shen]{qin2018vinsmono}
Tong Qin, Peiliang Li, and Shaojie Shen.
\newblock {VINS-Mono}: A robust and versatile monocular visual-inertial state
  estimator.
\newblock \emph{IEEE Transactions on Robotics}, 34\penalty0 (4):\penalty0
  1004--1020, 2018.

\bibitem[Sandstr{\"o}m et~al.(2025)Sandstr{\"o}m, Zhang, Tateno, Oechsle,
  Niemeyer, Zhang, Patel, Van~Gool, Oswald, and
  Tombari]{sandstrom2025splatslam}
Erik Sandstr{\"o}m, Ganlin Zhang, Keisuke Tateno, Michael Oechsle, Michael
  Niemeyer, Youmin Zhang, Manthan Patel, Luc Van~Gool, Martin~R. Oswald, and
  Federico Tombari.
\newblock {Splat-SLAM}: Globally optimized {RGB}-only {SLAM} with {3D}
  {Gaussians}.
\newblock In \emph{CVPRW}, 2025.

\bibitem[Sch{\"o}nberger and Frahm(2016)]{schonberger2016sfm}
Johannes~Lutz Sch{\"o}nberger and Jan-Michael Frahm.
\newblock Structure-from-motion revisited.
\newblock In \emph{CVPR}, 2016.

\bibitem[Teed and Deng(2021)]{teed2021droid}
Zachary Teed and Jia Deng.
\newblock {DROID-SLAM}: Deep visual {SLAM} for monocular, stereo, and {RGB-D}
  cameras.
\newblock In \emph{NeurIPS}, 2021.

\bibitem[Teed et~al.(2023)Teed, Lipson, and Deng]{teed2023dpvo}
Zachary Teed, Lahav Lipson, and Jia Deng.
\newblock Deep patch visual odometry.
\newblock In \emph{NeurIPS}, pages 39033--39051, 2023.

\bibitem[Tran and Ko{\v{s}}eck{\'a}(2026)]{tran2026varsplat}
Anh~Thuan Tran and Jana Ko{\v{s}}eck{\'a}.
\newblock {VarSplat}: Uncertainty-aware {3D} {Gaussian} splatting for robust
  {RGB-D} {SLAM}.
\newblock In \emph{CVPR}, 2026.

\bibitem[Wang et~al.(2017)Wang, Schw{\"o}rer, and Cremers]{wang2017stereodso}
Rui Wang, Martin Schw{\"o}rer, and Daniel Cremers.
\newblock Stereo {DSO}: Large-scale direct sparse visual odometry with stereo
  cameras.
\newblock In \emph{IEEE International Conference on Computer Vision (ICCV)},
  pages 3923--3931, 2017.

\bibitem[Wang and Deng(2026)]{wang2026waftstereo}
Yihan Wang and Jia Deng.
\newblock {WAFT-Stereo}: Warping-alone field transforms for stereo matching.
\newblock In \emph{ECCV}, pages 210--228. Springer, 2026.

\bibitem[Wen et~al.(2025)Wen, Liu, and Fang]{wen2025segsslam}
Tianci Wen, Zhiang Liu, and Yongchun Fang.
\newblock {SEGS-SLAM}: Structure-enhanced {3D} {Gaussian} splatting {SLAM} with
  appearance embedding.
\newblock In \emph{ICCV}, 2025.

\bibitem[Zeller(2018)]{zeller2018thesis}
Niclas Zeller.
\newblock \emph{Direct Plenoptic Odometry -- Robust Tracking and Mapping with a
  Light Field Camera}.
\newblock PhD thesis, Technische Universit{\"a}t M{\"u}nchen, 2018.
\newblock Deutsche Geod{\"a}tische Kommission, Reihe C, Heft 825.

\bibitem[Zeller et~al.(2015)Zeller, Quint, and Stilla]{zeller2015probabilistic}
Niclas Zeller, Franz Quint, and Uwe Stilla.
\newblock Establishing a probabilistic depth map from focused plenoptic
  cameras.
\newblock In \emph{International Conference on 3D Vision (3DV)}, pages 91--99,
  2015.

\bibitem[Zeller et~al.(2016)Zeller, Noury, Quint, Teuli{\`e}re, Stilla, and
  Dhome]{zeller2016metric}
Niclas Zeller, Charles-Antoine Noury, Franz Quint, C{\'e}line Teuli{\`e}re, Uwe
  Stilla, and Michel Dhome.
\newblock Metric calibration of a focused plenoptic camera based on a {3D}
  calibration target.
\newblock \emph{ISPRS Annals of the Photogrammetry, Remote Sensing and Spatial
  Information Sciences}, III-3:\penalty0 449--456, 2016.

\bibitem[Zeller et~al.(2017)Zeller, Quint, and Stilla]{zeller2017direct}
Niclas Zeller, Franz Quint, and Uwe Stilla.
\newblock From the calibration of a light-field camera to direct plenoptic
  odometry.
\newblock \emph{IEEE J. Sel. Top. Signal Process.}, 11\penalty0 (7):\penalty0
  1004--1019, 2017.

\bibitem[Zeller et~al.(2018{\natexlab{a}})Zeller, Quint, and
  Stilla]{zeller2018scale}
Niclas Zeller, Franz Quint, and Uwe Stilla.
\newblock Scale-awareness of light field camera based visual odometry.
\newblock In \emph{ECCV}, pages 732--747, 2018{\natexlab{a}}.

\bibitem[Zeller et~al.(2018{\natexlab{b}})Zeller, Quint, and
  Stilla]{zeller2018sspvo}
Niclas Zeller, Franz Quint, and Uwe Stilla.
\newblock A synchronized stereo and plenoptic visual odometry dataset.
\newblock \emph{arXiv preprint arXiv:1807.09372}, 2018{\natexlab{b}}.

\bibitem[Zhang et~al.(2024)Zhang, Sandstr{\"o}m, Zhang, Patel, Van~Gool, and
  Oswald]{zhang2024glorie}
Ganlin Zhang, Erik Sandstr{\"o}m, Youmin Zhang, Manthan Patel, Luc Van~Gool,
  and Martin~R. Oswald.
\newblock {GlORIE-SLAM}: Globally optimized {RGB}-only implicit encoding point
  cloud {SLAM}.
\newblock \emph{arXiv preprint arXiv:2403.19549}, 2024.

\bibitem[Zhang et~al.(2025)Zhang, Cheng, Skuddis, Zeller, Cremers, and
  Haala]{zhang2025hislam2}
Wei Zhang, Qing Cheng, David Skuddis, Niclas Zeller, Daniel Cremers, and
  Norbert Haala.
\newblock {HI-SLAM2}: Geometry-aware {Gaussian} {SLAM} for fast monocular scene
  reconstruction.
\newblock \emph{IEEE Transactions on Robotics}, 41:\penalty0 6478--6493, 2025.

\bibitem[Zollh{\"o}fer(2019)]{zollhofer2019rgbd}
Michael Zollh{\"o}fer.
\newblock Commodity {RGB-D} sensors: Data acquisition.
\newblock In \emph{{RGB-D} Image Analysis and Processing}, pages 3--13.
  Springer, 2019.

\end{thebibliography}
}

\end{document}